\documentclass[journal]{IEEEtran}

\usepackage{amsmath,amssymb}
\usepackage{mathtools}
\usepackage{graphicx}
\usepackage{cite}
\usepackage{booktabs}
\usepackage{tabularx}
\usepackage{array}
\usepackage[caption=false,font=footnotesize]{subfig}
\usepackage{acro}
\usepackage{placeins}
\usepackage[hidelinks]{hyperref}
\usepackage{stfloats}
\usepackage{tikz}
\usetikzlibrary{arrows.meta}
\mathtoolsset{showonlyrefs}
\newtheorem{condition}{Condition}

\DeclareAcronym{uav}{
  short = UAV,
  long  = uncrewed aerial vehicle
}

\DeclareAcronym{mav}{
  short = MAV,
  long  = micro aerial vehicle
}

\DeclareAcronym{fa}{
  short = FA,
  long  = fully actuated
}

\DeclareAcronym{dof}{
  short = DoF,
  long  = degree of freedom
}

\DeclareAcronym{sixdof}{
  short = 6-DoF,
  long  = six-degree-of-freedom
}

\DeclareAcronym{fws}{
  short = FWS,
  long  = feasible wrench set
}

\DeclareAcronym{fwp}{
  short = FWP,
  long  = feasible wrench polytope
}

\DeclareAcronym{ca}{
  short = CA,
  long  = control allocation
}

\DeclareAcronym{qp}{
  short = QP,
  long  = quadratic programming
}

\DeclareAcronym{wls}{
  short = WLS,
  long  = weighted least squares
}

\DeclareAcronym{mpc}{
  short = MPC,
  long  = model predictive control
}

\DeclareAcronym{nmpc}{
  short = NMPC,
  long  = nonlinear model predictive control
}

\DeclareAcronym{cfd}{
  short = CFD,
  long  = computational fluid dynamics
}

\DeclareAcronym{com}{
  short = CoM,
  long  = center of mass
}

\DeclareAcronym{esc}{
  short = ESC,
  long  = electronic speed controller
}

\DeclareAcronym{ndt}{
  short = NDT,
  long  = nondestructive testing
}

\title{Design Optimization of Fixed-Configuration Fully Actuated Multirotors}

\author{Mohssen~E.~Elshaar and Alan~F.~Lynch%
\thanks{This work was supported by the Natural Sciences and Engineering Research Council of Canada (NSERC) under Discovery Grant RGPIN-2023-04156.}%
\thanks{M.~E.~Elshaar and A.~F.~Lynch are with the Department of Electrical and Computer Engineering, University of Alberta, Edmonton, AB T6G 1H9, Canada (e-mail: elshaar@ualberta.ca; alynch@ualberta.ca).}%
}

\begin{document}

\maketitle

\begin{abstract}
Fixed-configuration \ac{fa} multirotors can be designed for many objectives, and the choice of objective shapes the rotor geometry, which determines the forces and moments the vehicle can generate and the actuator effort they require. Existing design optimization studies adopt different geometric models, feasibility constraints, and performance objectives, which makes their results difficult to compare. This paper reviews these studies under a unified formulation and derives analytical performance bounds and optimality conditions for four objectives: zero-moment force authority, minimum singular value, condition number, and hover effort. Since the design problems are non-convex, the bounds serve as a reference for the global optimality of numerical solutions, while the optimality conditions show how reaching one bound limits the remaining objectives. For a hexrotor, maximum force authority requires equally inclined thrust directions arranged in two triads and three times the hover effort of the isotropic designs. Isotropic allocation requires thrust directions perpendicular to the arms and cannot provide maximum force authority, and minimizing hover effort drives the allocation matrix toward rank deficiency. We then optimize a hexrotor for each objective under identical actuator limits and feasibility conditions. The results confirm these predictions and show that a moderate reduction in force authority substantially lowers hover effort. Since many geometrically distinct configurations achieve the same optimal performance, six of the original \(28\) design variables suffice to find an optimal solution for each objective under spatial symmetry. A planar configuration with only two variables still provides maximum force authority. An accompanying MATLAB toolkit is available at
\url{https://github.com/ANCL/FA_multirotor_toolkit}.
\end{abstract}

\begin{IEEEkeywords}
Aerial robotics, control allocation, design optimization, feasible wrench sets, fully actuated multirotors, thrust-vectoring vehicles.
\end{IEEEkeywords}

\section{Introduction}
\label{sec:introduction}

Conventional multirotor \acp{uav} produce thrust along a single body-fixed axis. To generate thrust laterally, they must tilt, changing their attitude. This becomes a limitation when a task requires the vehicle to move or exert force on the environment while maintaining a prescribed orientation, as in
contact inspection \cite{Bodie2019}, aerial manipulation \cite{Ryll2019}, or transport of attitude-sensitive payloads \cite{Park2023}. \Ac{fa} multirotors address this limitation by arranging their rotors to provide independent force and moment control. More precisely, full actuation requires the mapping from individual rotor thrusts to the vehicle wrench to have full row rank of six \cite{Michieletto2018,Hamandi2021}. Two main architectures are used for \ac{fa} \acp{uav}: fixed-configuration platforms, whose rotor positions and thrust directions remain unchanged, and actively reconfigurable platforms, whose thrust directions or structure can be varied \cite{Rashad2020_FullyActuatedMultirotor,Lin2025,Urakubo2023}.
Fixed-configuration platforms avoid the additional mechanical complexity, weight, and power consumption associated with active reconfiguration mechanisms. This paper therefore focuses on the design optimization of fixed-configuration multirotors.

\begin{table*}[!b]
\centering
\caption{Related literature surveys and the focus of the present paper.}
\label{tab:review_positioning}
\small
\setlength{\tabcolsep}{6pt}
\renewcommand{\arraystretch}{1.15}
\begin{tabularx}{\textwidth}{
@{}
>{\raggedright\arraybackslash}p{0.21\textwidth}
X
@{}
}
\toprule
Source &
Main topics covered \\
\midrule

Reviews \cite{Ruggiero2018,Ollero2019,Ollero2022} &
Aerial platforms for physical interaction, including control, planning, and applications. \\

Rashad et al.\ \cite{Rashad2020_FullyActuatedMultirotor} &
\Ac{fa} multirotor configurations, their allocation models, and design evaluation criteria. \\

Hamandi et al.\ \cite{Hamandi2021} &
Taxonomy linking multirotor actuation capabilities to the arrangement of atomic actuation units. \\

Urakubo and Budiyono \cite{Urakubo2023} &
Tilted and tiltable rotor systems, including mechanical design, aerodynamics, propulsion, and control. \\

Lin et al.\ \cite{Lin2025} &
\Ac{fa} multirotor configurations, control methods, and applications. \\

Shu et al.\ \cite{Shu2026} &
Thrust-vectoring multirotors, covering configuration analysis, control, planning, and data-driven methods. \\

Present paper &
\textbf{Literature survey:} Structured classification of design variables, constraints, and objectives for fixed-configuration \ac{fa} multirotors.
\par\smallskip
\textbf{Analytical study:} Performance bounds, optimality conditions, and relationships between four design objectives.
\par\smallskip
\textbf{Numerical study:} Comparison of optimal hexrotor configurations, their trade-offs, and their geometric diversity. \\

\bottomrule
\end{tabularx}
\end{table*}

The performance of a fixed-configuration multirotor depends on its rotor arrangement, which cannot be changed in flight. Designers must choose the number and placement of rotors, their thrust directions, and their thrust capabilities. Previous studies have optimized these choices for different objectives, including dynamic manipulability and translational acceleration \cite{Kiso2015}, trajectory control effort \cite{Rajappa2015}, force and moment generation \cite{Rashad2017}, and hover efficiency \cite{Jiang2017}. Other studies have examined trade-offs between wrench capability and hover effort \cite{ArellanoQuintana2018} or between maximum wrench generation and trajectory energy \cite{Schuster2019}. These objectives measure different aspects of performance and can lead to different rotor configurations.

Beyond choosing an optimization objective, designers must ensure that the rotor configuration provides the required actuation capabilities while satisfying practical design constraints. Some studies examined fundamental actuation properties, including hoverability, force-moment decoupling, and robustness to rotor failures \cite{Michieletto2018,Michieletto2017,Giribet2016}. Conditions for omnidirectional wrench generation using unidirectional thrusters have also been established \cite{Tognon2018}. Other studies incorporated practical design constraints, including vehicle weight, gravity compensation, and rotor interference \cite{Park2018}, thrust and reaction-torque limits \cite{Strawson2021}, and propulsion-system characteristics \cite{Kotarski2021}. Further formulations combined rotor geometry with motor-propeller selection, payload, and endurance requirements \cite{Chen2019,AlZubaidi2022,AlZubaidi2025}. More recently, task-oriented approaches have considered wrench requirements \cite{Park2024}, compared architectures under mission constraints \cite{AlZubaidi2025_Comparison}, and evaluated configurations through closed-loop task performance or predicted disturbance rejection \cite{Arza2025,Probine2026}.

These studies differ in their design variables, actuator assumptions, feasibility constraints, and performance objectives, which makes their results difficult to compare. Even under identical assumptions, the design problems are non-convex, and a numerical solver may converge to a local optimum. Without a known performance bound, the global optimality of the resulting design cannot be verified.

Existing literature surveys cover a broad range of \ac{fa} multirotor topics, including physical-interaction control, planning, and applications \cite{Ruggiero2018,Ollero2019,Ollero2022}. Some surveys focus on the foundations of full actuation, including discussions of \ac{fa} architectures and their design evaluation criteria \cite{Rashad2020_FullyActuatedMultirotor}, as well as a taxonomy linking multirotor actuation capabilities to rotor arrangement, treating each rotor as an atomic actuation unit (AAU) \cite{Hamandi2021}. Other surveys address \ac{fa} configurations and control methods \cite{Lin2025}, tilted-rotor design and maneuverability \cite{Urakubo2023}, or the broader modelling and control of thrust-vectoring vehicles \cite{Shu2026}.

This paper addresses both issues, the lack of a consistent basis for comparison and the unknown global optimality, through three contributions:
\begin{itemize}
    \item \textbf{Unified design formulation.} We organize existing design optimization studies under a unified problem formulation and classify their design variables, constraints, and objectives, providing a consistent basis for comparison.
    \item \textbf{Analytical bounds and optimality conditions.} We derive analytical performance bounds and optimality conditions for four design objectives: zero-moment force authority, minimum singular value, condition number, and hover effort. The bounds serve as a reference for global optimality, while the optimality conditions show how reaching one bound limits the remaining objectives and which geometric parameters remain free.
    \item \textbf{Comparative numerical study.} We optimize a hexrotor for each objective under identical conditions to isolate its effect on the optimal configuration. We also examine the trade-off between force authority and hover effort, the geometric diversity of optimal configurations, and the use of symmetric and planar parameterizations to reduce the number of design variables.
\end{itemize}
A MATLAB toolkit supports the numerical analyses.\footnote{Available at
\url{https://github.com/ANCL/FA_multirotor_toolkit}
} Table~\ref{tab:review_positioning} compares the scope of this paper with existing literature surveys.

\begingroup
\emergencystretch=1em
Section~\ref{sec:modelling_and_feasibility} introduces the rotor geometry and allocation model, explains how actuator limits constrain force and moment generation, and discusses the effects of aerodynamic interactions. Section~\ref{sec:optimal_design} reviews the design variables, constraints, and optimization objectives considered in the literature. Section~\ref{sec:analytical_bounds} derives performance bounds and optimality conditions for the four objectives and relates the objectives and the rotor geometry at each bound. Section~\ref{sec:comparative_design_study} validates these results numerically. Section~\ref{sec:conclusion} concludes the paper.\par
\endgroup
\section{Modelling and Feasibility}
\label{sec:modelling_and_feasibility}

The rotor geometry and thrust limits determine which forces and moments a multirotor can generate simultaneously.

\subsection{Rotor Geometry and Allocation Modelling}
\label{sec:allocation_model}
\begin{figure}[!htbp]
    \centering
    \includegraphics[width=0.4\textwidth]
    {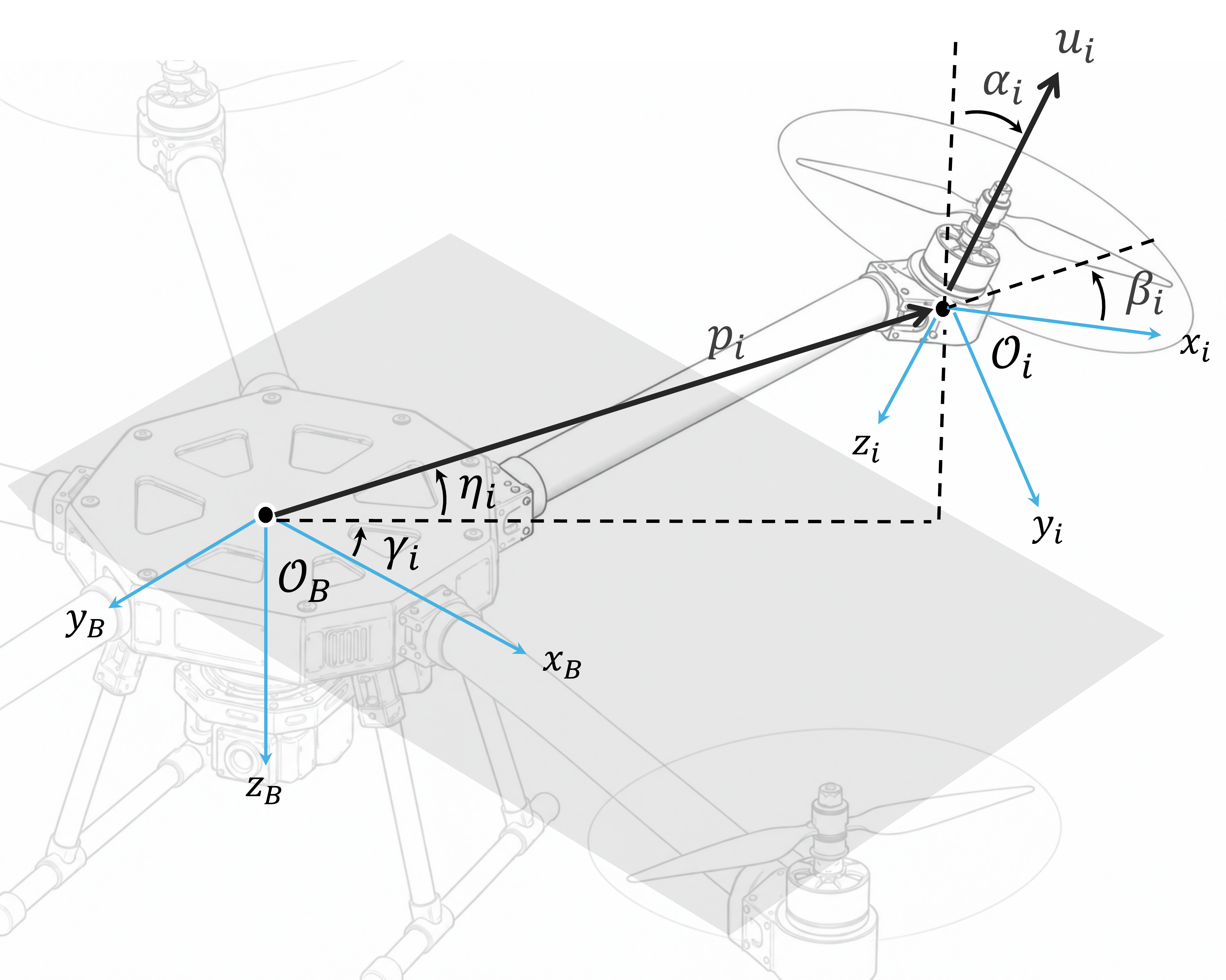}
    \caption{Rotor geometry and orientation relative to the body-fixed frame \(\mathcal{F}_B\).}
    \label{fig:rotor_geometry_parameterization}
\end{figure}

Fig.~\ref{fig:rotor_geometry_parameterization} illustrates the notation for modelling rotor geometry.
Consider a multirotor with \(N_p\) rotors and a body-fixed frame \(\mathcal{F}_B\), whose origin \(O_B\) is at the vehicle centre of mass and whose \(z_B\)-axis points downward. Each rotor \(i\) has an attached frame \(\mathcal{F}_i\), with its origin \(O_i\). 
We denote the position of \(O_i\) 
as \(p_i\in\mathbb{R}^3\) and the orientation of \(\mathcal{F}_i\) relative to \(\mathcal{F}_B\) as \(R^B_i\in SO(3)\). Hence, the pair \((p_i,R^B_i)\) specifies the pose of \(\mathcal{F}_i\) in \(SE(3)\). The pose of each rotor determines its contribution to the vehicle's total force and moment, forming the basis of the allocation model. Unless stated otherwise, vectors and wrenches are represented by their coordinates in \(\mathcal{F}_B\).

\subsubsection{Rotor Geometry and Orientation}
\label{subsec:rotor_geometry_orientation}
The vector \(p_i\) measures the position of \(O_i\) relative to  \(O_B\), and \(\ell_i=\lVert p_i\rVert_2\). The arm azimuth $\gamma_i$ is measured from the $x_B$-axis to the projection of $p_i$ onto the $x_B$-$y_B$ plane, and the elevation $\eta_i$ is measured from that plane to $p_i$.
Under the downward-positive \(z_B\)-axis convention, positive \(\eta_i\) places the rotor above the body plane. The rotor position is 
\begin{equation*}
    p_i
    =
    \ell_i
    \begin{bmatrix}
        \cos\gamma_i\cos\eta_i\\
        \sin\gamma_i\cos\eta_i\\
        -\sin\eta_i
    \end{bmatrix}.
    \label{eq:rotor_position}
\end{equation*}
Conventional multirotors have coplanar, uniformly spaced arms with \(\eta_i=0\). Numbering the rotors in order of increasing azimuth gives \(\gamma_i=2\pi(i-1)/N_p\), with the first arm aligned with the \(x_B\)-axis.

Let \(R_x(\theta)\), \(R_y(\theta)\), and \(R_z(\theta)\in SO(3)\) denote the elementary right-handed rotations about the corresponding coordinate axes. The orientation of the arm relative to $\mathcal{F}_B$ is described by the rotation matrix 
\begin{equation}
    R^B_{\mathrm{arm},i}=R_z(\gamma_i)R_y(\eta_i).
    \label{eq:arm_aligned_orientation}
\end{equation}

The cant angle \(\alpha_i\) describes rotor tilt about $p_i$, producing a 
tangential thrust component. The dihedral angle \(\beta_i\) describes radial tilt, producing a thrust component along $p_i$, directed inward for positive \(\beta_i\). The relative orientation of the rotor frame to $\mathcal{F}_B$ is described by the rotation matrix
\begin{equation}
    R^B_i=R^B_{\mathrm{arm},i}R_x(\alpha_i)R_y(\beta_i),
    \label{eq:rotor_orientation}
\end{equation}
where \(R^B_i\) maps vector coordinates from \(\mathcal{F}_i\) to \(\mathcal{F}_B\). With \(e_3=[\,0\;0\;1\,]^\top\), the rotor \(z_i\)-axis is \(z_i=R^B_i e_3\). The unit thrust direction \(u_i\in\mathbb{S}^2\) is defined opposite to this axis:
\begin{equation}
    u_i=-R^B_i e_3.
    \label{eq:thrust_direction}
\end{equation}

\subsubsection{Rotor Wrench Model}
\label{subsec:rotor_wrench_model}

Let \(\mu_i\in\mathbb{R}\) denote the axial thrust of rotor \(i\). Positive \(\mu_i\) produces force along \(u_i\), while negative \(\mu_i\) produces force in the opposite direction when reversible thrust is available. The rotor force is
\begin{equation}
    f_i=\mu_i u_i.
    \label{eq:rotor_force}
\end{equation}

The admissible interval \(\mu_{i,\min}\leq\mu_i\leq\mu_{i,\max}\) depends on the propulsion architecture. A unidirectional rotor satisfies \(0\leq\mu_{i,\min}<\mu_{i,\max}\), with \(\mu_{i,\min}=0\) in the ideal unidirectional-thrust model used in many design studies. Bidirectional or reversible propulsion permits \(\mu_{i,\min}<0<\mu_{i,\max}\) \cite{Rashad2017,Brescianini2018_OmnidirectionaMultirotorVehicle}.

The moment generated by rotor \(i\) consists of the thrust moment about \(O_B\) and the aerodynamic reaction torque:
\begin{equation}
    \tau_i
    =
    p_i\times f_i
    +
    \kappa_i s_i\mu_i u_i,
    \label{eq:rotor_moment}
\end{equation}
where \(\kappa_i \geq 0\) is the reaction-torque-to-thrust ratio, and \(s_i\in\{-1,+1\}\) is the spin assignment specifying the reaction-torque direction relative to the thrust \(\mu_i u_i\). The reaction torque opposes rotor angular velocity,
and both \(\kappa_i\) and \(s_i\) are assumed constant.
The wrench generated by rotor \(i\) is
\begin{equation}
    w_i
    =
    \begin{bmatrix}
        u_i\\
        p_i\times u_i+\kappa_i s_i u_i
    \end{bmatrix}\mu_i
    \in\mathbb{R}^6.
    \label{eq:single_rotor_wrench}
\end{equation}

\subsubsection{Allocation Matrix}
\label{subsec:allocation_matrix}

The rotor thrusts are collected in
\begin{equation}
    \mu=[\,\mu_1,\ldots,\mu_{N_p}\,]^\top
    \in\mathbb{R}^{N_p}.
    \label{eq:rotor_input_vector}
\end{equation}
The force and moment allocation matrices are defined by
\begin{equation}
\begin{aligned}
    A_f &= [\,u_1\ \cdots\ u_{N_p}\,] \in \mathbb{R}^{3\times N_p},\\
    a_{\tau,i} &= p_i\times u_i+\kappa_i s_i u_i,\\
    A_\tau &= [\,a_{\tau,1}\ \cdots\ a_{\tau,N_p}\,] \in \mathbb{R}^{3\times N_p}.
\end{aligned}
\label{eq:allocation_blocks}
\end{equation}
The contribution of rotor \(i\) forms the column
\begin{equation}
    a_i=
    \begin{bmatrix}
        u_i\\
        a_{\tau,i}
    \end{bmatrix}
    \in\mathbb{R}^6.
    \label{eq:allocation_column}
\end{equation}
The complete allocation matrix is
\begin{equation}
    A=[\,a_1\ \cdots\ a_{N_p}\,]
    =\begin{bmatrix}
        A_f\\
        A_\tau
    \end{bmatrix}
    \in\mathbb{R}^{6\times N_p},
    \label{eq:allocation_matrix}
\end{equation}
giving the total control wrench
\begin{equation}
    w=\sum_{i=1}^{N_p}w_i
    =\begin{bmatrix}
        f\\
        \tau
    \end{bmatrix}
    =A\mu.
    \label{eq:allocation_map}
\end{equation}

With fixed rotor positions, thrust directions, and reaction-torque coefficients, \(A\) is constant. The columns of \(A\) span 
a subspace of \(\mathbb{R}^6\). The rotor thrust 
limits \(\mu_{i,\min}\) and \(\mu_{i,\max}\) determine the feasible wrench set within this subspace.

\subsection{Actuation Properties and Feasible Wrench Geometry}
\label{sec:fixed_actuation_properties}

\subsubsection{Rank and Actuation Structure}

The rank of \(A\) is the dimension of the wrench subspace spanned by its columns.
A configuration is \ac{fa} if and only if
\begin{equation}
    \operatorname{rank}(A)=6.
    \label{eq:full_rank_condition}
\end{equation}
A configuration with \(\operatorname{rank}(A)<6\) is underactuated.

For a full-rank \(A\) and \(N_p=6\), we obtain a unique input allocation \(\mu\) for a given wrench \(w\), whereas \(N_p>6\) permits multiple allocations.
However, \eqref{eq:full_rank_condition} does not guarantee that a given wrench, including the wrench required for hover, can be generated within the rotor thrust limits \(\mu_{i,\min}\) and \(\mu_{i,\max}\).

\subsubsection{Bounded Force and Wrench Sets}
\label{sec:feasibility_polytopes}

The admissible thrust set is the Cartesian product of the individual rotor thrust intervals:
\begin{equation}
    \mathcal{K}
    =\prod_{i=1}^{N_p}
    [\mu_{i,\min},\mu_{i,\max}].
    \label{eq:admissible_thrust_set}
\end{equation}
Mapping the admissible thrusts through the allocation matrix gives the feasible wrench set
\begin{equation}
    \mathcal{W}
    =
    A\mathcal{K}
    =
    \left\{
    w\in\mathbb{R}^6
    \,\middle|\,
    w=A\mu,\;
    \mu\in\mathcal{K}
    \right\}.
    \label{eq:allowable_wrench_set}
\end{equation}
The projections of \(\mathcal{W}\) onto its force and moment components are
\begin{equation}
    \mathcal{F}
    =
    \left\{
    f\in\mathbb{R}^3
    \,\middle|\,
    f=A_f\mu,\;
    \mu\in\mathcal{K}
    \right\},
    \label{eq:feasible_force_set}
\end{equation}
and
\begin{equation}
    \mathcal{T}
    =
    \left\{
    \tau\in\mathbb{R}^3
    \,\middle|\,
    \tau=A_\tau\mu,\;
    \mu\in\mathcal{K}
    \right\}.
    \label{eq:feasible_torque_set}
\end{equation}
The force set attainable with zero moment is
\begin{equation}
    \mathcal{F}_0
    =
    \left\{
    f\in\mathbb{R}^3
    \,\middle|\,
    f=A_f\mu,\;
    A_\tau\mu=0,\;
    \mu\in\mathcal{K}
    \right\}.
    \label{eq:zero_moment_force_set}
\end{equation}
In general, \(\mathcal{F}_0\subseteq\mathcal{F}\), since some forces in \(\mathcal{F}\) can only be generated with a nonzero body moment.

The admissible thrust set \(\mathcal{K}\) is a hyperrectangle in \(\mathbb{R}^{N_p}\), reducing to a hypercube for identical rotor thrust limits. Its linear images \(\mathcal{W}\), \(\mathcal{F}\), and \(\mathcal{T}\) are bounded convex polytopes whose geometry depends on the rotor configuration and thrust limits. When all thrust directions are parallel, \(\mathcal{F}\) is one-dimensional, whereas \(\operatorname{rank}(A_f)=3\) gives a three-dimensional force set. Symmetric bidirectional thrust limits produce sets centred at the origin, while nonnegative or asymmetric limits can shift their centres, resulting in different authority in opposing directions.

\subsubsection{Hoverability and Omnidirectionality}

Hoverability is the ability to maintain a fixed position at a given attitude. Let \(m\) denote the vehicle mass and \(g\) the gravitational acceleration. For a given vehicle attitude, let \(\hat{d}\in\mathbb{S}^2\) denote the body-frame direction of the force required to balance gravity. The corresponding hover force and wrench are
\begin{equation}
    f_h=mg\hat{d},\qquad
    w_h
    =
    \begin{bmatrix}
        f_h\\
        0
    \end{bmatrix}.
    \label{eq:hover_wrench}
\end{equation}
Hoverability at that attitude requires \(w_h\in\mathcal{W}\), or equivalently
\begin{equation}
    f_h\in\mathcal{F}_0.
    \label{eq:hover_force_condition}
\end{equation}

Omnidirectionality 
extends hoverability to every vehicle attitude. As the attitude changes, the required hover force changes direction in the body frame. These forces form a sphere of radius \(mg\), centred at the origin, which must be contained in the zero-moment force set \(\mathcal{F}_0\):
\begin{equation}
    \left\{
        mg\hat{d}
        \,\middle|\,
        \hat{d}\in\mathbb{S}^2
    \right\}
    \subseteq
    \mathcal{F}_0.
    \label{eq:omnidirectional_hover_force_condition}
\end{equation}

\subsection{Aerodynamic Interaction and Model Validity}
\label{sec:aerodynamic_model_validity}

\subsubsection{Aerodynamic Extension of the Wrench Model}
\label{subsec:aerodynamic_corrected_allocation}

The allocation model in \eqref{eq:allocation_map} describes the wrench generated by the rotors using fixed geometric and propulsion parameters. However, aerodynamic interactions can alter rotor thrust and reaction torque, while vehicle motion and nearby surfaces can introduce additional forces and moments. These effects depend on the rotor inputs and operating conditions, denoted by \(\rho\), which include vehicle velocity, angular velocity, external airflow, and surface proximity. The resulting wrench is
\begin{equation}
    w_{\mathrm{eff}}
    =
    A\mu+\Delta w_{\mathrm{aero}}(\mu,\rho),
    \label{eq:aerodynamic_wrench_correction}
\end{equation}
where \(\Delta w_{\mathrm{aero}}\) represents the aerodynamic correction to the static allocation model.
A simplified model represents changes in rotor force and moment contributions through a corrected allocation matrix, while other aerodynamic loads are treated separately:
\begin{equation}
    w_{\mathrm{eff}}
    \approx
    \widetilde A(\rho)\mu+w_{\mathrm a}(\rho),
    \label{eq:aerodynamic_corrected_allocation}
\end{equation}
where \(\widetilde A(\rho)\) accounts for changes in rotor effectiveness and \(w_{\mathrm a}(\rho)\) represents the remaining aerodynamic forces and moments.

\subsubsection{Aerodynamic Effects}
\label{subsec:aerodynamic_effects_fixed_configurations}

Rotor orientation also affects the aerodynamic loads acting on the vehicle during motion. Abbaraju et al.\ \cite{Abbaraju2021} modelled multirotor dihedral effects, blade flapping, and air friction for the Dexterous Hexrotor. Wind-tunnel measurements and flight experiments showed how rotor cant angles and relative airflow influence the resulting forces and moments. These motion-dependent effects are not represented by the fixed geometric allocation matrix.

Interactions between rotor wakes and the vehicle body can alter thrust, reaction torque, and power consumption. Alvarez and Ning \cite{Alvarez2020_AerodynamicRotorRotor,Alvarez2020_HighFidelityModeling} investigated rotor interactions using vortex-based simulations and experimental comparisons, showing changes in rotor performance and unsteady loading. Erhard and Alonso \cite{Erhard2022} compared wake models for interacting rotor arrangements, highlighting differences in predicted thrust and power. Wind-tunnel and flight experiments by Herz et al.\ \cite{Herz2025} further demonstrated how vehicle geometry and flight conditions influence rotor performance. Beyond modelling these effects, Su et al.\ \cite{Su2022} incorporated downwash avoidance and thrust efficiency into the control allocation of an overactuated platform with actively tiltable rotors.

Ground proximity also changes rotor performance through interactions between rotor wakes and the surrounding surface. Garofano-Soldado et al.\ \cite{GarofanoSoldado2022} experimentally investigated tilted propellers near the ground, showing how thrust varies with rotor inclination and ground clearance. Their subsequent study extended this analysis to an \ac{fa} hexrotor, examining the effects of rotor spacing and wake interactions with the ground \cite{GarofanoSoldado2024}. The resulting ground-effect models were developed from static measurements and evaluated through flight experiments.

\section{Optimal Design Survey}
\label{sec:optimal_design}

To compare the design problems considered in the literature, we express each in terms of its design variables, constraints, and objective. Let \(\chi\) collect the variables that define a candidate configuration. Each candidate determines the allocation matrix \(A\), the admissible actuator set \(\mathcal K\), the feasible wrench set \(\mathcal W\), and any physical properties associated with the selected design. The design problem may therefore be written in the general form
\begin{equation}
    \chi^\star
    =
    \operatorname*{arg\,min}_{\chi\in\mathcal D}
    J(\chi),
    \label{eq:review_level_design_problem}
\end{equation}
where \(J\) is the objective function and \(\mathcal D\) denotes the set of candidates satisfying full-actuation, wrench feasibility, actuator limits, geometric, hardware, and robustness requirements.

\subsection{Design Variables and Parameterization}
\label{subsec:design_variables_parameterization}

Design variables specify which platform properties may change during optimization, while their parameterization determines how candidate configurations are represented. Depending on the design problem, these may include rotor count and topology, rotor geometry and vehicle dimensions, thrust directionality, and propulsion-component selection. Rotor geometry can be represented through each rotor's position \(p_i\) and thrust direction \(u_i\), or through the geometric
parameters \(\ell_i\), \(\gamma_i\), \(\eta_i\), \(\alpha_i\), and \(\beta_i\) introduced in Section~\ref{sec:allocation_model}. Symmetry, 
rotor pairing (e.g., \(\alpha_j=-\alpha_i\) for paired rotors \(i\) and \(j\)), and shared angles can reduce the number of independent design variables. Even when the same objective is considered, the choice of design variables and their parameterization can affect the optimal performance. Table~\ref{tab:design_variables} categorizes the design variables used in the literature.

\begin{table*}[!b]
\centering
\caption{Design-variable groups.}
\label{tab:design_variables}
\small
\begin{tabularx}{\textwidth}{@{}>{\raggedright\arraybackslash}p{0.23\textwidth}>{\raggedright\arraybackslash}X>{\raggedright\arraybackslash}p{0.33\textwidth}@{}}
\toprule
Variable group
&
Design variables and choices
&
Representative sources
\\
\midrule

Rotor count and topology
&
\(N_p\), rotor layout, and symmetry or pairing relations
&
\cite{Tognon2018,Hamandi2020,
Brescianini2018_OmnidirectionaMultirotorVehicle,Wang2022}
\\
\addlinespace[3pt]

Rotor positions and\newline platform dimensions
&
\(p_i\), \(\ell_i\), \(\gamma_i\), \(\eta_i\), vehicle dimensions, and end-effector placement
&
\cite{Nikou2015,Tadokoro2017,Park2018,Chen2019,
AlZubaidi2022,AlZubaidi2025}
\\
\addlinespace[3pt]

Thrust-axis orientations
&
\(u_i\), tilt angles \(\alpha_i\) and \(\beta_i\), or unoriented axes in \(\mathbb{RP}^{2}\)
&
\cite{Kiso2015,Rajappa2015,Rashad2017,Jiang2017,ArellanoQuintana2018,
Kotarski2017,Park2018,Strawson2021,Wang2022,
Nikou2015,Park2024,Franchi2025}
\\
\addlinespace[3pt]

Propulsion and actuator choices
&
Thrust directionality, rotor spin assignment, and motor-propeller selection
&
\cite{Park2018,Kotarski2021,Chen2019,AlZubaidi2022,AlZubaidi2025}
\\

\bottomrule
\end{tabularx}
\end{table*}

Rotor count \(N_p\) determines the number of columns in \(A\) and the potential for actuation redundancy. Certain actuation capabilities also require a minimum rotor count. For example, omnidirectional wrench generation with nonnegative rotor thrust requires at least seven rotors \cite{Tognon2018}, as realized by the O7+ platform \cite{Hamandi2020}. Design studies may compare different architectures or optimize rotor geometry within a selected layout. Brescianini and D'Andrea \cite{Brescianini2018_OmnidirectionaMultirotorVehicle} consider regular-solid layouts with different rotor counts, optimizing rotor orientations while keeping their positions fixed at the vertices. Wang et al.\ \cite{Wang2022} describe an eight-rotor configuration using two shared orientation angles. Al Zubaidi and Stol \cite{AlZubaidi2025_Comparison} compare three fixed-tilt architectures: a planetary hexrotor, a planar octorotor, and a stacked octorotor. Other studies fix the hexrotor architecture and optimize a smaller set of geometric variables \cite{Kiso2015,Rajappa2015,Rashad2017,Jiang2017}.

Within a selected architecture, studies differ in which geometric variables they optimize. Park et al.\ \cite{Park2018} vary 
rotor positions $p_i$, thrust directions $u_i$, and spin assignments $s_i$ under symmetry constraints. Tadokoro et al.\ \cite{Tadokoro2017} examine rotor arrangements and tilt angles under symmetry and coplanarity constraints. Strawson et al.\ \cite{Strawson2021} reduce twelve rotor-orientation variables to five using symmetry and rotor-axis constraints. Several studies keep rotor positions fixed and parameterize rotor orientations using two tilt angles. Rajappa et al.\ \cite{Rajappa2015} use two shared angles with prescribed sign patterns across the rotors. Rashad et al.\ \cite{Rashad2017} use a symmetric two-angle parameterization, while Jiang et al.\ \cite{Jiang2017} express the rotor orientations through cant and dihedral angles. Kotarski et al.\ \cite{Kotarski2017} represent the NFH6 configuration using a single shared passive rotor-tilt angle. Other studies optimize rotor-axis orientations without imposing shared-angle relations. Park and Kim \cite{Park2024} use the individual thrust unit vectors \(u_i\) as design variables. Franchi \cite{Franchi2025} optimizes unoriented rotor axes in \(\mathbb{RP}^{2}\), with rotor positions fixed at the chassis vertices.

Beyond rotor geometry, propulsion and hardware choices also influence the design space. Some studies assume unidirectional \cite{Tognon2018,Hamandi2020} or bidirectional thrust \cite{Brescianini2018_OmnidirectionaMultirotorVehicle,Rashad2017}, while others consider additional actuator and hardware parameters. Park et al.\ \cite{Park2018} optimize rotor spin assignments, and Kotarski et al.\ \cite{Kotarski2021} evaluate configurations using electric-propulsion-unit characteristics. Chen et al.\ \cite{Chen2019} and Al Zubaidi and Stol \cite{AlZubaidi2022,AlZubaidi2025} incorporate motor-propeller selection and vehicle dimensions into geometric design optimization. For aerial manipulation, Nikou et al.\ \cite{Nikou2015} also optimize end-effector placement.

The number and parameterization of design variables also influence the choice of optimization method. Low-dimensional angle parameterizations can be explored using parameter sweeps or constrained nonlinear optimization \cite{Kiso2015,Rajappa2015,Rashad2017,Jiang2017,Tadokoro2017,Wang2022}. Parameter sweeps are also used when geometry optimization includes motor-propeller selection \cite{Chen2019,AlZubaidi2022}. Optimizing rotor directions independently generally requires more design variables than shared-angle approaches \cite{Park2024}, while projective representations allow optimization over the manifold of unoriented rotor axes \cite{Franchi2025}. For joint geometry and component selection, Al Zubaidi and Stol \cite{AlZubaidi2025} use a two-stage method that first estimates suitable design parameters and then restricts the search over available propulsion components.

An important question is therefore whether simpler parameterizations can reduce the number of design variables without sacrificing optimal performance. This question is examined in Section~\ref{sec:comparative_design_study}.
\subsection{Constraint Families}
\label{subsec:constraint_families}

Design constraints determine which candidate configurations are feasible. They are grouped into six families (Table~\ref{tab:constraint_families}): actuation and hover, required-wrench feasibility, actuator bounds, geometry and integration, hardware and mission requirements, and rotor-failure robustness.

\subsubsection{Actuation and hover constraints}
\label{subsec:actuation_property_constraints}

\begin{table*}[!b]
\centering
\caption{Constraint families.}
\label{tab:constraint_families}
\small
\begin{tabularx}{\textwidth}{@{}>{\raggedright\arraybackslash}p{0.20\textwidth}>{\raggedright\arraybackslash}X>{\raggedright\arraybackslash}p{0.23\textwidth}@{}}
\toprule
Constraint family
&
Representative conditions
&
Representative sources
\\
\midrule

Actuation and hover
&
\(\operatorname{rank}(A)=6\);
\(w_h\in\mathcal W\);
\(Ab=0,\ b>0\) for omnidirectional wrench generation with nonnegative thrust
&
\cite{Rajappa2015,Michieletto2018,Tognon2018,Park2024}
\\
\addlinespace[3pt]

Required wrench
&
\(\mathcal R\subseteq\mathcal W\);
minimum directional force and moment capabilities
&
\cite{Nikou2015,Park2024,Xu2025,AlZubaidi2025}
\\
\addlinespace[3pt]

Actuator bounds
&
\(\mu_{i,\min}\leq\mu_i\leq\mu_{i,\max}\)
&
\cite{Tognon2018,Jiang2017,Park2024,AlZubaidi2025}
\\
\addlinespace[3pt]

Geometry and integration
&
Position and angle bounds, unit thrust directions,
symmetry, spacing, and clearance
&
\cite{Nikou2015,Rajappa2015,Park2018,Strawson2021,Arza2025,AlZubaidi2025}
\\
\addlinespace[3pt]

Hardware and mission
&
Payload, hover time, battery sizing, throttle and
bandwidth limits, component compatibility
&
\cite{Chen2019,AlZubaidi2022,AlZubaidi2025}
\\
\addlinespace[3pt]

Failure
&
\(w_h\in\mathcal W^{(k)}\), \(\forall k\in\mathcal C\);
post-failure rank or wrench requirements
&
\cite{Giribet2016,Michieletto2017,Michieletto2018,Michieletto2019}
\\

\bottomrule
\end{tabularx}
\end{table*}

Full actuation requires the full-rank condition in \eqref{eq:full_rank_condition}, but this alone does not guarantee hoverability under actuator limits. For \(w_h\) in~\eqref{eq:hover_wrench}, hover is feasible if and only if \(w_h\in\mathcal W\) or, equivalently, \(f_h\in\mathcal F_0\). Hovering at arbitrary attitudes requires the stronger condition in \eqref{eq:omnidirectional_hover_force_condition}. Michieletto et al.\ \cite{Michieletto2017,Michieletto2018} establish analytical conditions for these actuation and hoverability properties.

Optimization studies impose different conditions depending on the intended capability. Rajappa et al.\ \cite{Rajappa2015} impose full actuation while optimizing rotor orientations for a reference motion. For omnidirectional wrench generation with nonnegative thrust, Tognon and Franchi \cite{Tognon2018} show that full rank must be accompanied by a strictly positive internal allocation,
\begin{equation}
    Ab=0,
    \qquad
    b\in\mathbb{R}_{>0}^{N_p},
    \label{eq:positive_internal_allocation}
\end{equation}
which allows positive rotor thrusts to generate zero net wrench in the allocation model. Other studies impose minimum upward-force requirements \cite{Tadokoro2017,Park2018,Strawson2021}, while hover equilibrium under bounded thrust is enforced in~\cite{Park2024}.

\subsubsection{Required-wrench constraints}
\label{subsec:required_wrench_constraints}

A candidate design must generate the forces and moments required by its intended task. Let \(\mathcal R\subset\mathbb{R}^6\) denote the required wrench set, expressed in \(\mathcal F_B\) with moments about \(O_B\). Task feasibility requires
\begin{equation}
    \mathcal R\subseteq\mathcal W.
    \label{eq:task_wrench_set_containment}
\end{equation}
For tasks requiring force generation with zero net body moment, the corresponding force requirements can instead be checked against \(\mathcal F_0\), including gravity compensation when appropriate.

Park and Kim \cite{Park2024} enforce wrench-set containment for aerial contact manipulation, requiring each candidate geometry to generate a specified non-isotropic wrench set. Nikou et al.\ \cite{Nikou2015} impose end-effector force and moment requirements in the optimization of thruster geometry and tool placement. Xu et al.\ \cite{Xu2025} evaluate modular configurations against task-wrench requirements using actuation polytopes that account for thrust saturation and force-moment coupling. Other studies impose minimum directional capabilities rather than an explicitly defined wrench set. Al Zubaidi and Stol \cite{AlZubaidi2025}, for example, specify minimum force and moment capabilities in all directions for different design cases.

\subsubsection{Actuator-bound constraints}
\label{subsec:actuator_mechanism_constraints}

Actuator bounds define the admissible thrust set \(\mathcal K\) in~\eqref{eq:admissible_thrust_set} and limit the wrenches a configuration can generate. Each rotor satisfies \(\mu_{i,\min}\leq\mu_i\leq\mu_{i,\max}\), with the signs and magnitudes of these limits determining the size, symmetry, and position of the feasible wrench sets. Jiang et al.\ \cite{Jiang2017} evaluate force capability under bounded rotor speeds, while Strawson et al.\ \cite{Strawson2021} and Park and Kim \cite{Park2024} account for actuator saturation in their optimization. In hardware-aware designs, the thrust bounds depend on the selected motor-propeller combinations and their operating limits \cite{AlZubaidi2025}.

\subsubsection{Geometric and integration constraints}
\label{subsec:geometric_mechanical_constraints}
Geometric constraints restrict rotor positions and orientations to admissible layouts. They include bounds on rotor positions and tilt angles, minimum rotor spacing, and clearance requirements. Rajappa et al.\ \cite{Rajappa2015} restrict rotor tilt angles through angular bounds and sign relations, while Strawson et al.\ \cite{Strawson2021} impose unit thrust directions and symmetry constraints. Park et al.\ \cite{Park2018} constrain rotor attachment locations and use an experimentally determined separation condition to reduce inter-rotor interference. Nikou et al.\ \cite{Nikou2015} impose separation constraints between thruster airflow regions and require clearance between the thrusters and the end-effector. Arza et al.\ \cite{Arza2025} impose propeller and electronics clearances, airflow exclusion regions, symmetry, and manufacturability restrictions. Al Zubaidi and Stol \cite{AlZubaidi2022,AlZubaidi2025} impose geometric bounds and rotor non-overlap constraints.

\subsubsection{Hardware and mission constraints}
\label{subsec:hardware_system_constraints}

Hardware and mission constraints ensure that the selected components satisfy payload, endurance, and propulsion-performance requirements. Chen et al.\ \cite{Chen2019} impose payload, hover-time, hover-throttle, and response-bandwidth constraints. Al Zubaidi and Stol \cite{AlZubaidi2022} account for payload, hover time, battery sizing, and component compatibility, while their later study includes minimum rotor-bandwidth requirements \cite{AlZubaidi2025}. Hover-time feasibility is evaluated by estimating battery capacity from propulsion power consumption and accounting for the corresponding battery mass in the vehicle mass model \cite{Chen2019,AlZubaidi2022,AlZubaidi2025}.

\subsubsection{Failure constraints}
\label{subsec:failure_degradation_constraints}

Failure constraints require candidate designs to satisfy specified actuation, hover, or task requirements under actuator failures. Let \(\mathcal C\) denote the set of considered failure scenarios, including the complete loss or reduced effectiveness of one or more rotors. For each \(k\in\mathcal C\), let \(A^{(k)}\) and \(\mathcal K^{(k)}\) denote the allocation matrix and admissible input set under that scenario. The corresponding feasible wrench set is
\begin{equation}
    \mathcal W^{(k)}
    =
    A^{(k)}\mathcal K^{(k)},
    \qquad
    k\in\mathcal C.
    \label{eq:post_failure_wrench_set}
\end{equation}
Maintaining static hover at a given attitude under every considered failure scenario requires
\begin{equation}
    w_h\in\mathcal W^{(k)},
    \qquad
    \forall k\in\mathcal C.
    \label{eq:post_failure_hover_constraint}
\end{equation}
Stronger requirements may impose post-failure full rank or containment of the required wrench set \(\mathcal R\) within \(\mathcal W^{(k)}\).

Michieletto et al.\ \cite{Michieletto2017,Michieletto2018} analyze static hoverability under rotor failures. Giribet et al.\ \cite{Giribet2016} derive a symmetric fixed rotor tilt that preserves altitude and three-axis attitude control after any single motor failure in a 
hexrotor. Their design balances vertical thrust capability against worst-case disturbance-torque rejection. For star-shaped tilted multirotors, Michieletto et al.\ \cite{Michieletto2019} further establish how post-failure hoverability depends on rotor count and rotor-axis orientations.
\subsection{Objective Function Families}
\label{subsec:objective_function_families}

Objective functions reflect the performance priorities and operational needs of the intended multirotor platform, guiding design optimization toward its desired capabilities. The reviewed objectives are grouped into six families (Table~\ref{tab:objective_families}): feasible-set authority, allocation-map quality, dynamic capability, effort and efficiency, hardware and system performance, and closed-loop task performance.

\subsubsection{Feasible-set authority objectives}
\label{subsec:wrench_force_authority_objectives}

Authority objectives evaluate feasible force, moment, zero-moment force, or wrench sets through their directional capability and overall size. Let \(\mathcal A\subset\mathbb R^m\) denote the convex feasible set being evaluated, and let \(\hat n\in\mathbb S^{m-1}\) denote a unit normal, where \(\mathbb S^{m-1}=\{n\in\mathbb R^m:\|n\|_2=1\}\).
The support function is
\begin{equation}
    h_{\mathcal A}(\hat n)
    =
    \max_{a\in\mathcal A}\hat n^{\top}a.
    \label{eq:authority_support_function}
\end{equation}
It measures the largest projection of any point in \(\mathcal A\) onto \(\hat n\). Since every point \(a\in\mathcal A\) satisfies \(\hat n^\top a\leq h_{\mathcal A}(\hat n)\), the equality \(\hat n^\top a=h_{\mathcal A}(\hat n)\) defines a supporting hyperplane perpendicular to \(\hat n\) that touches the boundary of \(\mathcal A\).

For a feasible operating point \(c\in\mathcal A\), the perpendicular distance to this supporting hyperplane is \(h_{\mathcal A}(\hat n)-\hat n^\top c\). The minimum available margin about \(c\) is obtained by minimizing this distance over all unit normals:
\begin{equation}
    r_{\mathcal A}(c)
    =
    \min_{\hat n\in\mathbb S^{m-1}}
    \left[
        h_{\mathcal A}(\hat n)-\hat n^{\top}c
    \right].
    \label{eq:point_centered_radius}
\end{equation}
For the convex feasible sets considered here, \(r_{\mathcal A}(c)\) is the radius of the largest Euclidean ball centred at \(c\) and contained in \(\mathcal A\). Choosing \(c=0\), when feasible, measures the margin about the origin. Depending on the objective, \(\mathcal A\) may represent \(\mathcal F\) in~\eqref{eq:feasible_force_set}, \(\mathcal T\) in~\eqref{eq:feasible_torque_set}, \(\mathcal F_0\) in~\eqref{eq:zero_moment_force_set}, or a consistently normalized form of \(\mathcal W\). For example, when \(\mathcal A=\mathcal F_0\) and \(c=f_h\), \(r_{\mathcal F_0}(f_h)\) is the largest additional force the vehicle can generate in every direction about hover without inducing a moment.

For the minimization problem~\eqref{eq:review_level_design_problem}, representative authority objectives are
\begin{equation}
    J = -r_{\mathcal A}(c),\quad
    J = -\sum_{j=1}^{n}q_jh_{\mathcal A}(\hat n_j),\quad
    J = -V(\mathcal A),
\label{eq:representative_authority_objectives}
\end{equation}
where \(q_j\geq0\) weights direction \(\hat n_j\), and \(V(\mathcal A)\) denotes the set volume. These objectives emphasize the minimum available margin, selected directional capabilities, or overall set size.

Minimum-radius objectives appear in several design studies. Rashad et al.\ \cite{Rashad2017} optimize guaranteed force and moment radii, separately or through a weighted combination that scales the moment measure by the arm length. Brescianini and D'Andrea \cite{Brescianini2018_OmnidirectionaMultirotorVehicle} maximize the radius of an origin-centred ball contained in a dimensionless attainable thrust-and-moment set. Arellano-Quintana et al.\ \cite{ArellanoQuintana2018} maximize \(r_{\mathcal W}(w_h)\). Perin et al.\ \cite{Perin2024} compare inner- and outer-radius criteria with zero-moment force volume and hover-plane area to evaluate different aspects of force authority.

Other studies emphasize selected force and moment capabilities. Park et al.\ \cite{Park2018} optimize weighted minimum force and moment capabilities while accounting for vehicle weight. Strawson et al.\ \cite{Strawson2021} assign different weights to positive and negative force and moment authority along selected body axes. Jiang et al.\ \cite{Jiang2017} combine lateral force-exertion capability with hovering efficiency, while Wang et al.\ \cite{Wang2022} optimize a weighted combination of force and moment authority.

\subsubsection{Allocation-map quality objectives}
\label{subsec:allocation_map_quality_objectives}

Allocation-map objectives assess how effectively actuator inputs generate forces and moments in different directions. Singular-value-based criteria characterize the directional gains and isotropy of the allocation matrix, with consistent scaling of actuator inputs and wrench coordinates. Let
\begin{equation}
    \mu=D\nu,
    \qquad
    \bar w=Sw,
    \qquad
    \bar A=SAD,
    \qquad
    \bar w=\bar A\nu,
    \label{eq:normalized_allocation_map}
\end{equation}
where \(\nu\) is a dimensionless actuator-input vector, \(D\) is a diagonal matrix of actuator scales, and \(S\) scales the wrench coordinates. One force-moment scaling is
\begin{equation}
    S
    =
    \begin{bmatrix}
        I_3 & 0\\
        0 & L^{-1}I_3
    \end{bmatrix},
    \label{eq:wrench_coordinate_scaling}
\end{equation}
where \(L>0\) is a characteristic length used to express moments in force-equivalent units.

The six singular values of \(\bar A\in\mathbb R^{6\times N_p}\), ordered as
\(\sigma_1(\bar A)\geq\cdots\geq\sigma_6(\bar A)\geq0\),
characterize its principal input-to-wrench gains. For a full-row-rank allocation matrix, all six singular values are positive. Mapping the Euclidean input ball \(\|\nu\|_2\leq1\) through \(\bar A\) produces a wrench ellipsoid whose six principal semi-axis lengths correspond to these singular values. The largest and smallest singular values, \(\sigma_{\max}(\bar A)=\sigma_1(\bar A)\) and \(\sigma_{\min}(\bar A)=\sigma_6(\bar A)\), represent the strongest and weakest principal gains, respectively.

The condition number evaluates the uniformity of these gains:
\begin{equation}
    J
    =
    C(\bar A)
    =
    \frac{\sigma_{\max}(\bar A)}
         {\sigma_{\min}(\bar A)}.
    \label{eq:allocation_condition_objective}
\end{equation}
For a full-row-rank matrix, \(C(\bar A)=1\) indicates isotropy in the adopted scaled coordinates, with equal gains in all principal directions. Larger values indicate increasing anisotropy. Tognon and Franchi \cite{Tognon2018} minimize \(C(\bar A)\) with wrench coordinates scaled according to a prescribed wrench ellipsoid. They require a balanced positive internal allocation for unidirectional thrust. This approach supports the design of their O7+ platform \cite{Hamandi2020}.

The weakest principal gain can be maximized through
\begin{equation}
    J
    =
    -\sigma_{\min}(\bar A).
    \label{eq:minimum_singular_value_objective}
\end{equation}
Brescianini and D'Andrea \cite{Brescianini2018_OmnidirectionaMultirotorVehicle} impose equal singular values for rotational invariance and derive an upper bound on \(\sigma_{\min}\) for their normalized thrust-and-moment map.

An objective involving all six singular values is
\begin{equation}
    J
    =
    -\sum_{j=1}^{6}
    \log(\sigma_j(\bar A)+\epsilon),
    \qquad
    \epsilon>0.
    \label{eq:allocation_log_volume_objective}
\end{equation}
Here, \(\epsilon\) is a small positive constant that prevents evaluating \(\log(0)\). Franchi \cite{Franchi2025} uses this log-volume objective with the moment rows scaled by the characteristic length \(L\). The objective aims to maximize the volume of the wrench ellipsoid, which is proportional to the product of the six singular values.

\subsubsection{Dynamic-capability objectives}
\label{subsec:dynamic_capability_objectives}

Dynamic-capability objectives evaluate the acceleration authority of a multirotor while accounting for its mass and rotational inertia. For a body with an origin at the centre of mass, define the generalized mass-inertia matrix
\begin{equation}
    H
    =
    \begin{bmatrix}
        mI_3 & 0\\
        0 & \mathcal I
    \end{bmatrix},
    \label{eq:generalized_mass_inertia_matrix}
\end{equation}
where \(m\) is the vehicle mass and \(\mathcal I\) is its rotational inertia matrix. Using the actuator scaling \(D\) in~\eqref{eq:normalized_allocation_map}, the scaled input-to-acceleration map is
\begin{equation}
    \bar G
    =
    QH^{-1}AD,
    \label{eq:normalized_acceleration_map}
\end{equation}
where \(Q\) is a diagonal matrix that scales the linear and angular acceleration coordinates. The matrix \(\bar G\) thus relates actuator inputs to their contributions to translational and rotational acceleration, accounting for the vehicle's mass and inertia.

A dynamic-manipulability index is
\begin{equation}
    \mathcal M
    =
    \sqrt{\det(\bar G\bar G^{\top})}.
    \label{eq:dynamic_manipulability_index}
\end{equation}
This quantity is proportional to the volume of the acceleration ellipsoid generated by 
inputs satisfying 
\(\|\nu\|_2\leq1\). Maximizing \(\mathcal M\) therefore favours designs with greater combined acceleration capability across the principal directions.

Kiso et al.\ \cite{Kiso2015} use translational and rotational dynamic manipulability, along with maximum translational acceleration, in a sequential constrained design study that accounts for payload and gravity. Tadokoro et al.\ \cite{Tadokoro2017} evaluate translational, rotational, and total dynamic manipulability at a specified point on the vehicle and optimize these criteria subject to hover requirements.

\begin{table*}[!t]
\centering
\caption{Objective-function families.}
\label{tab:objective_families}
\small
\begin{tabularx}{\textwidth}{@{}>{\raggedright\arraybackslash}p{0.23\textwidth}>{\raggedright\arraybackslash}X>{\raggedright\arraybackslash}p{0.26\textwidth}@{}}
\toprule
Objective family
&
Representative formulations
&
Representative sources
\\
\midrule

Feasible-set authority
&
\(
-r_{\mathcal A}(c),\quad
-\displaystyle\sum_{j=1}^{n}q_jh_{\mathcal A}(\hat n_j),\quad
-V(\mathcal A)
\)
&
\cite{Rashad2017,Brescianini2018_OmnidirectionaMultirotorVehicle,
ArellanoQuintana2018,Perin2024,Park2018,Strawson2021,Jiang2017,Wang2022}
\\
\addlinespace[4pt]

Allocation-map quality
&
\(
C(\bar A),\quad
-\sigma_{\min}(\bar A),\quad
-\displaystyle\sum_{j=1}^{6}\log(\sigma_j(\bar A)+\epsilon)
\)
&
\cite{Tognon2018,Brescianini2018_OmnidirectionaMultirotorVehicle,Franchi2025}
\\
\addlinespace[4pt]

Dynamic capability
&
\(
\mathcal M=
\sqrt{\det(\bar G\bar G^{\top})}
\)
&
\cite{Kiso2015,Tadokoro2017}
\\
\addlinespace[4pt]

Effort and efficiency
&
\(
\displaystyle\int_{0}^{t_f}\lVert\mu(t)\rVert_2\,\mathrm dt,\quad
\displaystyle\sum_{i=1}^{N_p}\mu_{h,i}^{3/2}
\)
&
\cite{Rajappa2015,Schuster2019,Jiang2017,ArellanoQuintana2018,Park2024}
\\
\addlinespace[4pt]

Hardware and system
&
Rotor bandwidth, vehicle mass, and airframe diameter
&
\cite{Chen2019,AlZubaidi2022,AlZubaidi2025}
\\
\addlinespace[4pt]

Closed-loop task performance
&
Control performance and disturbance robustness
&
\cite{Arza2025,Probine2026}
\\

\bottomrule
\end{tabularx}
\end{table*}

\subsubsection{Effort and efficiency objectives}
\label{subsec:effort_energy_objectives}

Effort and efficiency objectives evaluate the actuator demand and energy consumption associated with hovering or executing a trajectory. Rajappa et al.\ \cite{Rajappa2015} optimize rotor tilt angles by minimizing the integrated norm of the squared rotor-speed inputs along a reference trajectory. Under their identical-rotor thrust model, this is proportional to the thrust-input norm, allowing the objective to be expressed as
\begin{equation}
    J
    \propto
    \int_{0}^{t_f}
    \lVert\mu(t)\rVert_2\,\mathrm dt,
    \label{eq:trajectory_effort_objective}
\end{equation}
where \(t_f\) is the trajectory duration. The optimal tilt angles depend on the reference trajectory. Schuster et al.\ \cite{Schuster2019} minimize energy consumption along wrench trajectories by integrating the required propulsion power, using a power-thrust relationship fitted to motor-propeller data. They compare energy-optimal configurations with designs optimized for maximum wrench generation.

Other studies balance force or wrench capability against hovering efficiency. Jiang et al.\ \cite{Jiang2017} optimize a weighted combination of force-exertion capability and hovering efficiency, adjusting the weights according to the intended application. Their physical sampling configuration prioritizes lateral force exertion, while their mapping configuration emphasizes hovering efficiency. Let \(\mu_h\) be a nonnegative hover-thrust allocation satisfying \(A\mu_h=w_h\), where \(\mu_{h,i}\) is the thrust of rotor \(i\) in hover. Arellano-Quintana et al.\ \cite{ArellanoQuintana2018} use Pareto optimization to maximize \(r_{\mathcal W}(w_h)\) and minimize hover effort. The latter objective can be expressed in quadratic form as
\begin{equation}
    J=\lVert\mu_h\rVert_2^2=\sum_{i=1}^{N_p}\mu_{h,i}^2.
    \label{eq:quadratic_hover_effort}
\end{equation}
Park and Kim \cite{Park2024} minimize hovering power subject to task-specific wrench requirements. Under their induced-power model, rotor power is proportional to thrust raised to the power \(3/2\), so the objective is
\begin{equation}
    J
    =
    \sum_{i=1}^{N_p}
    \mu_{h,i}^{3/2}.
    \label{eq:hover_power_objective}
\end{equation}

\subsubsection{Hardware and system objectives}
\label{subsec:hardware_system_objectives}

Hardware and system objectives address propulsion bandwidth, vehicle mass, and physical dimensions according to the intended platform performance. Chen et al.\ \cite{Chen2019} maximize horizontal actuation bandwidth and minimize vehicle diameter. Al Zubaidi and Stol \cite{AlZubaidi2022} maximize horizontal-force bandwidth for a heterogeneous fixed-tilt platform. Their later study optimizes rotor bandwidth or total vehicle mass across different design cases \cite{AlZubaidi2025}.

\subsubsection{Closed-loop task-performance objectives}
\label{subsec:closed_loop_design_objectives}

Closed-loop task-performance objectives evaluate candidate designs through their control performance during tasks or disturbances. Arza et al.\ \cite{Arza2025} optimize motor placement using waypoint-navigation scores obtained from a trained controller. Probine et al.\ \cite{Probine2026} develop reduced-order predictors of closed-loop wind-disturbance rejection for fixed \ac{fa} octocopters and validate their predictions through nonlinear simulations, providing a performance criterion for design evaluation.

\subsection{Accounting for Aerodynamic Effects in Design}
\label{subsec:aerodynamic_design_validation}

The aerodynamic effects discussed in Section~\ref{sec:aerodynamic_model_validity} can influence actuator effectiveness and the achievable wrench capability of optimized configurations. Strawson et al.\ \cite{Strawson2021} incorporate experimentally measured propulsion characteristics into design optimization. Aerodynamic corrections can also be considered when evaluating candidate designs under task-relevant operating conditions. Veenstra et al.\ \cite{Veenstra2026} demonstrate how attitude-dependent wrench identification improves wrench estimation and physical-interaction performance.

\section{Performance Bounds and Optimality}
\label{sec:analytical_bounds}

The studies surveyed in Section~\ref{sec:optimal_design} optimize their objectives largely numerically, each under its own parameterization, constraints, and actuator model. Since the design problems are non-convex, a numerical solution may be only a local optimum, and no common reference exists for the best achievable value of each objective.

One way to address this issue is to bound the objective analytically. Brescianini and D'Andrea~\cite{Brescianini2018_OmnidirectionaMultirotorVehicle} derive such a bound on \(\sigma_{\min}\) for their normalized thrust-and-moment map, with equal singular values imposed for rotational invariance. We extend this idea to four objectives from Section~\ref{subsec:objective_function_families} that capture force capability, allocation quality, and hover effort: the zero-moment force authority \(r_{\mathcal F_0}(f_h)\) (Section~\ref{subsec:wrench_force_authority_objectives}), the minimum singular value \(\sigma_{\min}(\bar A)\) and condition number \(C(\bar A)\) (Section~\ref{subsec:allocation_map_quality_objectives}), and the quadratic hover effort \(\lVert\mu_h\rVert_2^2\) (Section~\ref{subsec:effort_energy_objectives}).

For each bound, we also derive the conditions on the allocation matrix \(A\) under which it is attained. Through~\eqref{eq:allocation_blocks}, these conditions constrain the rotor positions \(p_i\) and thrust directions \(u_i\). A feasible design that reaches its bound is globally optimal for that objective. We then use these optimality conditions to determine how attaining each bound affects the other objectives (Section~\ref{subsec:values_at_bounds}) and how much geometric freedom remains (Section~\ref{subsec:geometric_freedom}).

We impose the normalized actuator bounds \(0\leq\mu_i\leq1\) and require \(\operatorname{rank}(A)=6\). We use the normalization in~\eqref{eq:normalized_allocation_map} and~\eqref{eq:wrench_coordinate_scaling} with \(\bar A=A\).

Our derivation of the bound on \(r_{\mathcal F_0}(f_h)\) relies on each feasible wrench \(w\) having a unique input \(\mu\). For \(N_p>6\), the null space of \(A\) has dimension \(N_p-6\), so \(\mu\) can change without changing \(w\). We therefore derive this bound for \(N_p=6\) and leave \(N_p>6\) to future work. The bounds on \(\sigma_{\min}(\bar A)\), \(C(\bar A)\), and \(\lVert\mu_h\rVert_2^2\) apply to any \(N_p\geq6\).

\subsection{Zero-Moment Force Authority}

\subsubsection{Performance Bound}

For \(N_p=6\), \(A\) is square and nonsingular. We evaluate \(r_{\mathcal F_0}(f_h)\) for level hover with \(f_h=[0,0,-1]^\top\in\mathcal F_0\). The maximum thrust per rotor equals the vehicle weight. Each force \(f\in\mathcal F_0\) corresponds to a unique rotor input given by
\begin{equation}
    \begin{gathered}
        \mu=Bf,\qquad
        B=A^{-1}[\,I_3\;\; 0_{3\times3}\,]^\top,\\
        A_fB=I_3,\qquad A_\tau B=0.
    \end{gathered}
    \label{eq:app_force_mapping}
\end{equation}
Let \(b_i^\top \) denote row \(i\) of \(B\in\mathbb R^{6\times3}\). At hover, the input and thrust margin of rotor \(i\) are
\begin{subequations}
\label{eq:app_hover_relations}
\begin{equation}
    \mu_{h,i}=b_i^\top f_h=-b_{i,3},
    \label{eq:app_hover_input}
\end{equation}
\begin{equation}
    \Delta_i=\min\{\mu_{h,i},1-\mu_{h,i}\}\leq\frac12,
    \label{eq:app_hover_margin}
\end{equation}
\end{subequations}
where \(\Delta_i\) is the distance from \(\mu_{h,i}\) to the nearest actuator limit.

The thrust margin limits how far the force can vary about \(f_h\). A perturbation \(\Delta f\) changes the input of rotor \(i\) by \(b_i^\top \Delta f\). Over a ball of radius \(r\), the largest magnitude of this change is \(r\lVert b_i\rVert_2\), which cannot exceed \(\Delta_i\). The most restrictive rotor therefore determines the radius,
\begin{equation}
    r=r_{\mathcal F_0}(f_h)
    =\min_{i:\lVert b_i\rVert_2>0}
    \frac{\Delta_i}{\lVert b_i\rVert_2}.
    \label{eq:app_force_radius}
\end{equation}
A rotor with \(b_i=0\) imposes no restriction because its input is constant. For each remaining rotor,~\eqref{eq:app_hover_input} and~\eqref{eq:app_hover_margin} give \(\Delta_i\leq\mu_{h,i}=|b_{i,3}|\leq\lVert b_i\rVert_2\). Thus,~\eqref{eq:app_force_radius} gives \(0\leq r\leq1\).

The bound \(r\leq1\) follows from considering each rotor separately. However, the vectors \(b_i\) cannot be chosen independently. By~\eqref{eq:app_force_mapping}, they must satisfy \(\sum_{i=1}^6 u_i b_i^\top =A_fB=I_3\). Since \(b_{i,3}\) determines the hover thrust, we leave it unchanged and scale the two horizontal components of \(b_i\) by a common factor \(t\geq1\). Each choice of \(t\) gives an upper bound on \(r\). Since \(r\) must satisfy all these bounds simultaneously, we seek the smallest among them. Defining \(W_t=\operatorname{diag}(t,t,1)\) and taking the trace of \(W_t A_f B\) gives
\begin{equation}
    \xi_i=u_i^\top W_tb_i,\qquad
    \sum_{i=1}^{6}\xi_i=\operatorname{tr}(W_tA_fB)=2t+1.
    \label{eq:app_weighted_directions}
\end{equation}
Since \(\lVert u_i\rVert_2=1\), the Cauchy--Schwarz inequality gives
\begin{equation}
    |\xi_i|\leq\lVert W_tb_i\rVert_2.
    \label{eq:app_force_cauchy}
\end{equation}
The choice of \(W_t\) lets us express this norm in terms of \(\mu_{h,i}\). By~\eqref{eq:app_hover_input},
\begin{equation*}
    \lVert W_tb_i\rVert_2^2
    =t^2\lVert b_i\rVert_2^2-(t^2-1)\mu_{h,i}^2.
\end{equation*}
The actuator limits give \(r\lVert b_i\rVert_2\leq\Delta_i\) by~\eqref{eq:app_force_radius} and \(\Delta_i\leq\mu_{h,i}\) by~\eqref{eq:app_hover_margin}. Hence,
\begin{equation}
\begin{aligned}
    r^2\lVert W_tb_i\rVert_2^2
    &\leq t^2\Delta_i^2-(t^2-1)r^2\mu_{h,i}^2\\
    &\leq\left[t^2-(t^2-1)r^2\right]\Delta_i^2\\
    &\leq\frac14\left[t^2-(t^2-1)r^2\right],
\end{aligned}
\label{eq:app_weighted_norm_bound}
\end{equation}
where the last step follows from \(\Delta_i\leq1/2\) and \(0\leq r\leq1\). By~\eqref{eq:app_force_cauchy} and~\eqref{eq:app_weighted_norm_bound}, each rotor satisfies
\begin{equation}
    r|\xi_i|\leq\frac12\sqrt{t^2-(t^2-1)r^2}.
    \label{eq:app_actuator_radius_bound}
\end{equation}
The six terms \(\xi_i\) sum to \(2t+1\) by~\eqref{eq:app_weighted_directions}. Applying the triangle inequality and~\eqref{eq:app_actuator_radius_bound} to this sum gives
\begin{equation}
    r(2t+1)\leq r\sum_{i=1}^{6}|\xi_i|
    \leq3\sqrt{t^2-(t^2-1)r^2}.
    \label{eq:app_summed_force_bound}
\end{equation}
Squaring~\eqref{eq:app_summed_force_bound} and rearranging gives
\begin{equation*}
    r^2\left(13+\frac4t-\frac8{t^2}\right)\leq9.
\end{equation*}
To minimize the upper bound on \(r\), we maximize the coefficient of \(r^2\) over \(t\geq1\). The maximum occurs at \(t=4\), giving \(r^2\leq2/3\). Hence,
\begin{equation}
    r_{\mathcal F_0}(f_h)\leq\sqrt{\frac23}.
    \label{eq:app_force_authority_bound}
\end{equation}

\subsubsection{Optimality Conditions}
\label{subsec:authority_conditions}
We derive three necessary and sufficient conditions on \(p_i\) and \(u_i\) for a hexrotor to attain the bound in~\eqref{eq:app_force_authority_bound}.
To determine the angle between \(u_i\) and \(f_h\), we first find \(\mu_{h,i}\) for each rotor. Setting \(r=\sqrt{2/3}\) and \(t=4\) in~\eqref{eq:app_weighted_norm_bound} gives \(\lVert W_4 b_i\rVert_2\leq3\Delta_i\). Combining this result with~\eqref{eq:app_force_cauchy} and~\eqref{eq:app_hover_margin} yields
\begin{equation}
    \xi_i \leq \lVert W_4 b_i\rVert_2
    \leq 3\Delta_i \leq \frac32.
    \label{eq:authority_rotor_margin}
\end{equation}
The six terms \(\xi_i\) sum to \(9\) by~\eqref{eq:app_weighted_directions}. Since none can exceed \(3/2\), each must equal \(3/2\). It follows from~\eqref{eq:authority_rotor_margin} that every rotor has the maximum margin \(\Delta_i=1/2\). Each \(\mu_{h,i}\) therefore lies midway between its limits, with equal room to increase and decrease the thrust, so
\begin{equation}
    \mu_{h,i}=\frac12,\qquad \lVert\mu_h\rVert_2^2=\frac32.
    \label{eq:authority_hover_effort}
\end{equation}

It also follows from~\eqref{eq:authority_rotor_margin} that \(\xi_i=\lVert W_4 b_i\rVert_2=3/2\). Equality in the Cauchy--Schwarz inequality requires \(W_4 b_i\) to be parallel to \(u_i\), so
\begin{equation}
    W_4 b_i=\tfrac32 u_i.
    \label{eq:authority_rotor_direction}
\end{equation}
Its third component, with \(b_{i,3}=-\mu_{h,i}=-1/2\), gives the first condition.
\begin{condition}[Thrust Inclination]
\label{cond:inclination}
The thrust directions satisfy
\begin{equation}
    u_{i,3}=-\tfrac13,\qquad i=1,\ldots,6.
    \label{eq:authority_inclination}
\end{equation}
\end{condition}
Thus, \(u_i^\top f_h=1/3\), corresponding to an inclination of \(\cos^{-1}(1/3)\) for all six rotors.

Solving~\eqref{eq:authority_rotor_direction} for \(b_i\) and stacking the six rows \(b_i^\top \) gives
\begin{equation}
    B=\tfrac32 A_f^\top W_4^{-1}.
    \label{eq:authority_force_map}
\end{equation}
Substituting~\eqref{eq:authority_force_map} into the first identity in~\eqref{eq:app_force_mapping} gives the second condition.
\begin{condition}[Force Allocation at Maximum Authority]
\label{cond:authority_force}
The force allocation matrix satisfies
\begin{equation}
    A_f A_f^\top =\tfrac23 W_4=\operatorname{diag}(8/3,8/3,2/3).
    \label{eq:authority_gram}
\end{equation}
\end{condition}
With the inclination of each \(u_i\) fixed by Condition~\ref{cond:inclination}, Condition~\ref{cond:authority_force} constrains their azimuthal arrangement about \(f_h\).

The second identity in~\eqref{eq:app_force_mapping} requires \(A_\tau B=0\). Substituting~\eqref{eq:authority_force_map} and multiplying on the right by \(W_4\) yields the third condition.
\begin{condition}[Force--Moment Orthogonality]
\label{cond:orthogonality}
The force and moment allocation matrices satisfy
\begin{equation}
    A_\tau A_f^\top =0.
    \label{eq:authority_orthogonality}
\end{equation}
\end{condition}
For given \(u_i\), Condition~\ref{cond:orthogonality} constrains \(p_i\) so that the thrust variations \(B\Delta f\) produce no net moment.

Conversely, suppose a hexrotor satisfies Conditions~\ref{cond:inclination}--\ref{cond:orthogonality}. The matrix \(B\) in~\eqref{eq:authority_force_map} then satisfies both identities in~\eqref{eq:app_force_mapping}, so it is the unique force mapping. Each of its rows satisfies~\eqref{eq:authority_rotor_direction}, and Condition~\ref{cond:inclination} gives \(\mu_{h,i}=\Delta_i=1/2\). Hence, \(\lVert b_i\rVert_2^2=3/8\) for every rotor, and~\eqref{eq:app_force_radius} gives \(r=\sqrt{2/3}\). The bound in~\eqref{eq:app_force_authority_bound} is therefore attained if and only if Conditions~\ref{cond:inclination}--\ref{cond:orthogonality} hold.

\subsection{Minimum Singular Value}
\label{subsec:minimum_singular_value}

\subsubsection{Performance Bound}
The columns of \(A_f\) in~\eqref{eq:allocation_blocks} are unit vectors, so \(\operatorname{tr}(A_fA_f^\top )=N_p\). The average of the three eigenvalues of \(A_fA_f^\top \) is therefore \(N_p/3\). Let \(\lambda_{\min}(\cdot)\) denote the smallest eigenvalue. Since \(A_fA_f^\top\) is a principal submatrix of \(AA^\top\), the smallest eigenvalue of \(AA^\top\) cannot exceed that of \(A_fA_f^\top\). Thus,
\[
    \sigma_{\min}^2(\bar A)=\lambda_{\min}(AA^\top )
    \leq\lambda_{\min}(A_fA_f^\top )\leq\frac{N_p}{3}.
\]
Taking square roots gives
\begin{equation}
    \sigma_{\min}(\bar A)\leq\sqrt{\frac{N_p}{3}}.
    \label{eq:minimum_singular_value_bound}
\end{equation}

\subsubsection{Optimality Conditions}
Attaining the bound in~\eqref{eq:minimum_singular_value_bound} requires isotropic force allocation, orthogonality between \(A_f\) and \(A_\tau\), and sufficient moment capability in every direction. To derive these requirements, we use the block structure of \(A\) in~\eqref{eq:allocation_blocks} to write
\begin{equation}
    AA^\top =
    \begin{bmatrix}
        A_fA_f^\top & A_fA_\tau^\top \\
        A_\tau A_f^\top & A_\tau A_\tau^\top 
    \end{bmatrix}.
    \label{eq:allocation_gram_blocks}
\end{equation}

Suppose \(\sigma_{\min}(\bar A)=\sqrt{N_p/3}\). The smallest eigenvalue of \(A_fA_f^\top \) must then equal the average of its three eigenvalues. All three are therefore equal, which gives the following condition.
\begin{condition}[Isotropic Force Allocation]
\label{cond:force_isotropy}
The force allocation matrix satisfies
\begin{equation}
    A_fA_f^\top =\frac{N_p}{3}I_3.
    \label{eq:spectral_force_isotropy}
\end{equation}
\end{condition}

By~\eqref{eq:allocation_gram_blocks} and Condition~\ref{cond:force_isotropy}, the first three diagonal entries of \(AA^\top \) equal its smallest eigenvalue. Hence, Condition~\ref{cond:orthogonality} must also hold~\cite{HornJohnson2012}.

With \(AA^\top \) block diagonal, its smallest eigenvalue is the smaller of \(N_p/3\) and \(\lambda_{\min}(A_\tau A_\tau^\top )\), which gives the last condition.
\begin{condition}[Minimum Moment Allocation]
\label{cond:minimum_moment}
The moment allocation matrix satisfies
\begin{equation}
    \lambda_{\min}(A_\tau A_\tau^\top )\geq\frac{N_p}{3}.
    \label{eq:spectral_minimum_moment}
\end{equation}
\end{condition}
Hence, the bound in~\eqref{eq:minimum_singular_value_bound} is reached if and only if Conditions~\ref{cond:orthogonality}--\ref{cond:minimum_moment} hold.

\subsection{Condition Number}
\label{subsec:condition_number_bound}

\subsubsection{Performance Bound}
Since \(\bar A\) has full row rank, \(\sigma_{\max}(\bar A)\geq\sigma_{\min}(\bar A)>0\). By~\eqref{eq:allocation_condition_objective},
\begin{equation}
    C(\bar A)=\frac{\sigma_{\max}(\bar A)}{\sigma_{\min}(\bar A)}\geq1.
    \label{eq:condition_number_bound}
\end{equation}

\subsubsection{Optimality Conditions}
\(C(\bar A)=1\) if and only if all six singular values are equal. In this case, \(AA^\top\) is a scalar multiple of \(I_6\). Since \(\operatorname{tr}(A_fA_f^\top)=N_p\), this scalar equals \(N_p/3\). Hence,
\begin{equation}
    C(\bar A)=1
    \quad\Longleftrightarrow\quad
    AA^\top =\frac{N_p}{3}I_6.
    \label{eq:spectral_wrench_isotropy}
\end{equation}
By~\eqref{eq:allocation_gram_blocks}, this is equivalent to Conditions~\ref{cond:orthogonality} and~\ref{cond:force_isotropy} together with the following condition.
\begin{condition}[Isotropic Moment Allocation]
\label{cond:moment_isotropy}
The moment allocation matrix satisfies
\begin{equation}
    A_\tau A_\tau^\top =\frac{N_p}{3}I_3.
    \label{eq:spectral_moment_isotropy}
\end{equation}
\end{condition}
Condition~\ref{cond:moment_isotropy} requires isotropic moment allocation and implies Condition~\ref{cond:minimum_moment}. Consequently, a design that minimizes \(C(\bar A)\) also maximizes \(\sigma_{\min}(\bar A)\).

\subsection{Hover Effort}

\subsubsection{Performance Bound}
For \(f_h\neq0\), any feasible \(\mu_h\) satisfies \(A_f\mu_h=f_h\) and \(A_\tau\mu_h=0\). Applying the Cauchy--Schwarz inequality to \(\mu_{h,1},\ldots,\mu_{h,N_p}\) gives
\begin{subequations}
\begin{equation}
    \left(\sum_{i=1}^{N_p}\mu_{h,i}\right)^2
    \leq N_p\sum_{i=1}^{N_p}\mu_{h,i}^2
    =N_p\lVert\mu_h\rVert_2^2.
    \label{eq:hover_input_sum}
\end{equation}
Since \(f_h=\sum_{i=1}^{N_p}\mu_{h,i}u_i\), \(\lVert u_i\rVert_2=1\), and \(\mu_{h,i}\geq0\), the triangle inequality gives
\begin{equation}
    \lVert f_h\rVert_2\leq\sum_{i=1}^{N_p}\mu_{h,i}.
    \label{eq:hover_force_sum}
\end{equation}
\end{subequations}
Combining~\eqref{eq:hover_input_sum} and~\eqref{eq:hover_force_sum} yields
\begin{equation}
    \lVert\mu_h\rVert_2^2
    \geq\frac{\lVert f_h\rVert_2^2}{N_p}.
    \label{eq:general_hover_effort_bound}
\end{equation}

\subsubsection{Optimality Conditions}
To reach the bound in~\eqref{eq:general_hover_effort_bound}, all \(\mu_{h,i}\) must be equal by~\eqref{eq:hover_input_sum}, and all \(u_i\) must align with \(f_h\) by~\eqref{eq:hover_force_sum}.
\begin{condition}[Thrust Alignment]
\label{cond:alignment}
The hover inputs and thrust directions satisfy
\begin{equation}
    \mu_{h,i}=\frac{\lVert f_h\rVert_2}{N_p},\qquad
    u_i=\frac{f_h}{\lVert f_h\rVert_2},\qquad i=1,\ldots,N_p.
    \label{eq:hover_bound_conditions}
\end{equation}
\end{condition}
Condition~\ref{cond:alignment} makes all columns of \(A_f\) identical, so \(\operatorname{rank}(A_f)=1\) and \(\operatorname{rank}(A)\leq4\). An \ac{fa} multirotor therefore cannot reach the \(\lVert\mu_h\rVert_2^2\) bound.

\subsection{Objective Values at the Performance Bounds}
\label{subsec:values_at_bounds}
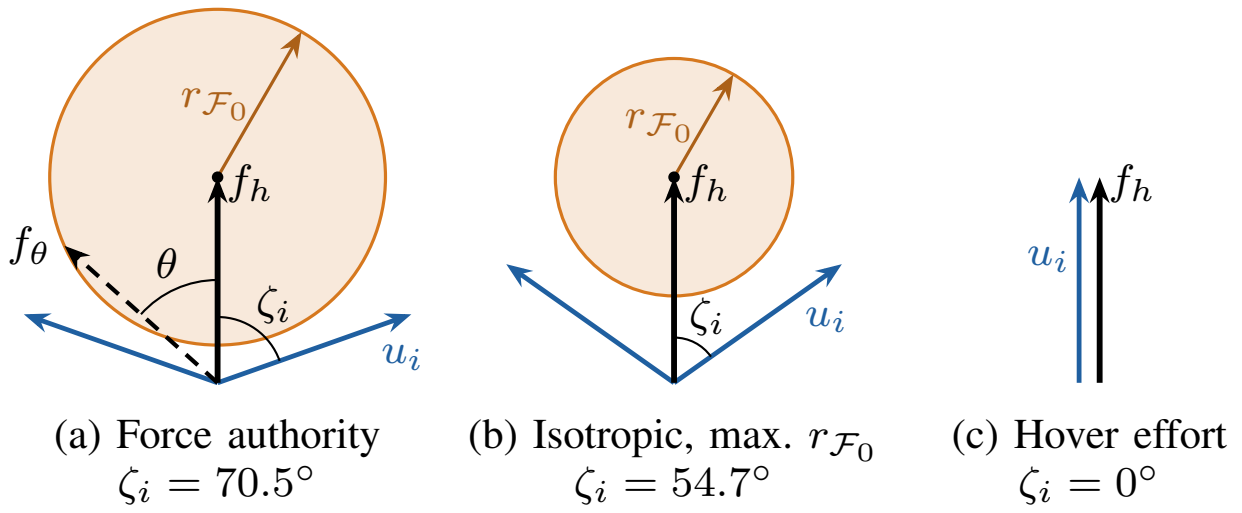
\begin{figure}[!htpb]
    \centering
    % Physical interpretation of the performance bounds (column width)
\begin{tikzpicture}[x=1.36cm,y=1.36cm,>={Stealth[length=1.7mm,width=1.3mm]},
    every node/.style={font=\footnotesize,inner sep=1.2pt}]
  \definecolor{thrust}{RGB}{31,95,160}
  \definecolor{margin}{RGB}{214,120,30}
  \tikzset{
    uvec/.style={->,draw=thrust,text=thrust,line width=0.9pt},
    fvec/.style={->,draw=black,line width=1.1pt},
    ball/.style={fill=margin!16,draw=margin,line width=0.6pt},
    ang/.style={line width=0.4pt}}
  % ---------- (a) force authority ----------
  \begin{scope}[shift={(0,0)}]
    \draw[ball] (0,1) circle[radius=0.8165];
    \draw[uvec] (0,0) -- (19.47:1) node[below right,pos=0.80,yshift=-1.5pt,xshift=0pt] {\(u_i\)};
    \draw[uvec] (0,0) -- (160.53:1);
    \draw[fvec] (0,0) -- (0,1) node[right,pos=0.97] {\(f_h\)};
    \draw[->,densely dashed,line width=0.8pt] (0,0) -- (138.19:1) node[left,inner sep=2pt] {\(f_\theta\)};
    \draw[ang] (90:0.32) arc[start angle=90,end angle=19.47,radius=0.32];
    \node at (54:0.47) {\(\zeta_i\)};
    \draw[ang] (90:0.50) arc[start angle=90,end angle=138.19,radius=0.50];
    \node at (113:0.63) {\(\theta\)};
    \draw[->,margin!80!black,line width=0.6pt] (0,1) -- ++(60:0.8165) node[midway,left,inner sep=1pt] {\(r_{\mathcal F_0}\)};
    \fill (0,1) circle[radius=0.028];
    \node[align=center,below] at (0,-0.14) {(a) Force authority\\\(\zeta_i=70.5^\circ\)};
  \end{scope}
  % ---------- (b) isotropic ----------
  \begin{scope}[shift={(2.22,0)}]
    \draw[ball] (0,1) circle[radius=0.5774];
    \draw[uvec] (0,0) -- (35.26:1) node[below right,pos=0.72,inner sep=1.5pt] {\(u_i\)};
    \draw[uvec] (0,0) -- (144.74:1);
    \draw[fvec] (0,0) -- (0,1) node[right,pos=0.97] {\(f_h\)};
    \draw[ang] (90:0.22) arc[start angle=90,end angle=35.26,radius=0.22];
    \node at (63:0.36) {\(\zeta_i\)};
    \draw[->,margin!80!black,line width=0.6pt] (0,1) -- ++(60:0.5774) node[midway,left,inner sep=1pt] {\(r_{\mathcal F_0}\)};
    \fill (0,1) circle[radius=0.028];
    \node[align=center,below] at (0,-0.14) {(b) Isotropic, max.\ \(r_{\mathcal F_0}\)\\\(\zeta_i=54.7^\circ\)};
  \end{scope}
  % ---------- (c) hover effort ----------
  \begin{scope}[shift={(4.24,0)}]
    \draw[uvec] (-0.05,0) -- (-0.05,1) node[left,pos=0.6] {\(u_i\)};
    \draw[fvec] (0.05,0) -- (0.05,1) node[right,pos=0.97] {\(f_h\)};
    \node[align=center,below] at (0,-0.14) {(c) Hover effort\\\(\zeta_i=0^\circ\)};
  \end{scope}
\end{tikzpicture}
    \caption{Thrust inclinations \(\zeta_i\) and force authority \(r_{\mathcal F_0}\) at the performance bounds.}
    \label{fig:physical_interpretation}
\end{figure}

The optimality conditions that attain one bound also constrain the remaining objectives. For \(N_p=6\) and \(f_h=[0,0,-1]^\top\), these effects are illustrated by the inclination \(\zeta_i=\cos^{-1}(u_i^\top f_h)\) of each \(u_i\) relative to \(f_h\): tilting the rotors away from \(f_h\) can increase \(r_{\mathcal F_0}\) at the cost of higher \(\lVert\mu_h\rVert_2^2\). Fig.~\ref{fig:physical_interpretation} shows \(\zeta_i\) at each bound, and Table~\ref{tab:values_at_bounds} lists the resulting values of all four objectives, with arrows indicating whether higher (\(\uparrow\)) or lower (\(\downarrow\)) values are preferred. Sections~\ref{subsec:values_authority}--\ref{subsec:values_hover} derive these values.

\begin{table}[!htpb]
    \caption{Objective values at each performance bound.}
    \label{tab:values_at_bounds}
    \centering
    \footnotesize
    \renewcommand{\arraystretch}{1.15}
    \begin{tabular}{@{}lcccc@{}}
        \toprule
        At the bound of
        & \(r_{\mathcal F_0}\,\uparrow\)
        & \(\sigma_{\min}\,\uparrow\)
        & \(C\,\downarrow\)
        & \(\lVert\mu_h\rVert_2^2\,\downarrow\) \\
        \midrule
        Force authority
        & \(\sqrt{2/3}\) & \(\leq\sqrt{2/3}\) & \(\geq2\) & \(3/2\) \\
        Minimum singular value
        & \(\leq1/\sqrt{3}\) & \(\sqrt{2}\) & \(\geq1\) & \(1/2\) \\
        Condition number
        & \(\leq1/\sqrt{3}\) & \(\sqrt{2}\) & \(1\) & \(1/2\) \\
        Hover effort
        & \(0\) & \(0\) & \(\infty\) & \(1/6\) \\
        \bottomrule
    \end{tabular}
\end{table}

\subsubsection{Force Authority}
\label{subsec:values_authority}
By Condition~\ref{cond:inclination}, \(\zeta_i=70.5^\circ\) for all rotors, as shown in Fig.~\ref{fig:physical_interpretation}(a). The thrust components perpendicular to \(f_h\) cancel in hover, and \(\mu_{h,i}=1/2\) by~\eqref{eq:authority_hover_effort}. The vehicle can therefore generate an additional force of \(\sqrt{2/3}\) times its weight in any direction without rolling or pitching. When it rolls or pitches by \(\theta\), the required hover force \(f_\theta\) is \(f_h\) rotated by \(\theta\), so \(\lVert f_\theta-f_h\rVert_2=\sqrt{2-2\cos\theta}\). Hover therefore remains feasible for tilts up to \(\theta=\cos^{-1}(2/3)=48.2^\circ\) in every direction.

This authority limits the remaining objectives. By Conditions~\ref{cond:authority_force} and~\ref{cond:orthogonality}, \(AA^\top \) is block diagonal and its eigenvalues include \(8/3\) and \(2/3\). Hence,
\[
    \sigma_{\min}(\bar A)\leq\sqrt{2/3},\qquad
    C(\bar A)\geq2,\qquad
    \lVert\mu_h\rVert_2^2=3/2.
\]

\subsubsection{Minimum Singular Value and Condition Number}
\label{subsec:values_spectral}
Designs at either bound satisfy Conditions~\ref{cond:orthogonality} and~\ref{cond:force_isotropy}. The matrix \(A_f^\top /2\) then satisfies~\eqref{eq:app_force_mapping}, so \(b_i=u_i/2\) and \(\mu_{h,i}=\cos\zeta_i/2\). Since \(\sum_{i=1}^{6}\cos^2\zeta_i=f_h^\top A_fA_f^\top f_h=2\), \eqref{eq:app_force_radius} gives
\[
    r_{\mathcal F_0}(f_h)=\min_i\cos\zeta_i\leq1/\sqrt3,\qquad
    \lVert\mu_h\rVert_2^2=1/2.
\]
Since \(1/\sqrt{3}<\sqrt{2/3}\), neither objective can maximize \(r_{\mathcal F_0}(f_h)\). The rotor with the largest \(\zeta_i\) determines \(r_{\mathcal F_0}\). The bound \(1/\sqrt{3}\) is attained when \(\zeta_i=54.7^\circ\) for all six rotors (Fig.~\ref{fig:physical_interpretation}(b)). If \(\zeta_i=90^\circ\) for any rotor, then \(\mu_{h,i}=0\) and the rotor cannot reverse thrust. Thus, even with isotropic allocation, \(r_{\mathcal F_0}\) can be zero.

Both bounds give \(\sigma_{\min}(\bar A)=\sqrt2\). However, minimizing \(C(\bar A)\) requires isotropic moment allocation, whereas maximizing \(\sigma_{\min}(\bar A)\) allows the eigenvalues of \(A_\tau A_\tau^\top\) to exceed \(2\). Consequently, \(C(\bar A)\) can exceed \(1\) at maximum \(\sigma_{\min}(\bar A)\).

\subsubsection{Hover Effort}
\label{subsec:values_hover}
By Condition~\ref{cond:alignment}, \(\zeta_i\to0\) for all rotors as \(\lVert\mu_h\rVert_2^2\to1/6\) (Fig.~\ref{fig:physical_interpretation}(c)). All thrust then supports the weight, and no force perpendicular to \(f_h\) can be generated without rolling or pitching. In the limit, \(A\) loses rank, while \(\operatorname{tr}(A_fA_f^\top )=6\) keeps \(\sigma_{\max}(\bar A)\geq\sqrt2\). Hence,
\[
    r_{\mathcal F_0}(f_h)\to0,\qquad
    \sigma_{\min}(\bar A)\to0,\qquad
    C(\bar A)\to\infty.
\]

\subsection{Geometric Freedom at the Performance Bounds}
\label{subsec:geometric_freedom}
Different rotor configurations can attain the same performance bound. Each rotor \(i\) has three position parameters \((\ell_i,\gamma_i,\eta_i)\) and two orientation angles \((\alpha_i,\beta_i)\), giving \(5N_p\) geometric parameters in total (\(30\) for \(N_p=6\)). Conditions on \(A_f\) restrict \(u_i\), while those on \(A_\tau\) constrain the moment arms \(\lVert p_i\times u_i\rVert_2\). Conditions coupling the two blocks restrict the choice of \(p_i\) for given \(u_i\).

Each independent scalar equation in Conditions~\ref{cond:inclination}--\ref{cond:force_isotropy}, \ref{cond:moment_isotropy}, and~\ref{cond:alignment} removes one geometric parameter, whereas Condition~\ref{cond:minimum_moment} is an inequality that restricts the admissible parameter range. Equations that involve neither \(p_i\) nor \(u_i\) remove none. Both Condition~\ref{cond:orthogonality} and hover moment balance under Condition~\ref{cond:alignment} require \(\sum_{i=1}^{N_p}\kappa_i s_i=0\), so a hexrotor with identical rotors must have three spinning in each direction.

Table~\ref{tab:geometric_freedom} summarizes the independent equations imposed on \(A_f\), \(A_\tau\), their coupling, and the remaining free parameters for a hexrotor. In the \(A_\tau\) column, a dash indicates no separate constraint, whereas \(0\) indicates an inequality. The derivations are given in Appendix~\ref{app:free_parameters}, and Sections~\ref{subsec:freedom_authority}--\ref{subsec:freedom_hover} describe the geometry that remains free at each bound.

\begin{table}[!htpb]
    \caption{Equation counts and free parameters (\(N_p=6\), \(30\) total).}
    \label{tab:geometric_freedom}
    \centering
    \footnotesize
    \renewcommand{\arraystretch}{1.2}
    \setlength{\tabcolsep}{3pt}
    \begin{tabular*}{\columnwidth}{@{\extracolsep{\fill}}lcccc@{}}
        \toprule
        & \multicolumn{3}{c}{Equations imposed on} & \\
        \cmidrule(lr){2-4}
        At the bound of
        & \begin{tabular}[c]{@{}c@{}}\(A_f\)\\[-2pt]\scriptsize(\(u_i\))\end{tabular}
        & \begin{tabular}[c]{@{}c@{}}\(A_\tau\)\\[-2pt]\scriptsize(\(\lVert p_i\times u_i\rVert_2\))\end{tabular}
        & \begin{tabular}[c]{@{}c@{}}Coupling\\[-2pt]\scriptsize(\(p_i\))\end{tabular}
        & Free \\
        \midrule
        Force authority & \(10\) & -- & \(8\) & \(12\) \\
        Min.\ singular value & \(5\) & \(0\) & \(8\) & \(17\) \\
        Condition number & \(5\) & \(6\) & \(8\) & \(11\) \\
        Hover effort & \(12\) & -- & \(2\) & \(16\) \\
        \bottomrule
    \end{tabular*}
\end{table}

\subsubsection{Force Authority}
\label{subsec:freedom_authority}
\begin{figure}[!htpb]
    \centering
    % Thrust directions at maximum force authority, viewed from above (z_B points into the page).
% Angles are measured clockwise from x_B.
\begin{tikzpicture}[x=1.22cm,y=1.22cm,>={Stealth[length=1.7mm,width=1.3mm]},
    every node/.style={font=\footnotesize,inner sep=1.5pt}]
  \definecolor{groupa}{RGB}{31,95,160}
  \definecolor{groupb}{RGB}{214,120,30}
  \def\groupA{%
    \filldraw[fill=groupa!10,draw=groupa!55,line width=0.5pt] (52:1) -- (-68:1) -- (172:1) -- cycle;}
  \def\vecA{\foreach \a in {52,-68,172} \draw[->,draw=groupa,line width=1.1pt] (0,0) -- (\a:0.943);}
  % ---------- (a) one triad ----------
  \begin{scope}[shift={(0,0)}]
    \draw[black!30,line width=0.4pt] (0,0) circle[radius=1];
    \groupA
    \draw[->,line width=0.5pt] (0,0) -- (0,1.42) node[above] {\(x_B\)};
    \draw[->,line width=0.5pt] (0,0) -- (1.42,0) node[right] {\(y_B\)};
    \vecA
    \foreach \a in {52,-68,172} \fill[groupa] (\a:1) circle[radius=0.045];
    \node[text=groupa] at (27:0.55) {\(u_i\)};
    \node[text=groupa] at (51:1.34) {\(e^{\mathrm j\varphi_i}\)};
    \draw[->,line width=0.6pt] (90:0.62) arc[start angle=90,end angle=52,radius=0.62];
    \node at (72:0.77) {\(\varphi_i\)};
    \foreach \s in {52,-68,172} \draw[->,line width=0.7pt] ({\s-12}:1.12) arc[start angle={\s-12},end angle={\s-108},radius=1.12];
    \node at (-22:1.46) {\(120^\circ\)};
    \node at (-128:1.38) {\(120^\circ\)};
    \node at (118:1.36) {\(120^\circ\)};
    \fill (0,0) circle[radius=0.03];
    \node[align=center,below] at (0,-1.36) {(a) One triad};
  \end{scope}
  % ---------- (b) both groups ----------
  \begin{scope}[shift={(3.45,0)}]
    \draw[black!30,line width=0.4pt] (0,0) circle[radius=1];
    \groupA
    \filldraw[fill=groupb,fill opacity=0.10,draw=groupb!70,line width=0.5pt,densely dashed] (12:1) -- (-108:1) -- (132:1) -- cycle;
    \vecA
    \foreach \a in {12,-108,132} \draw[->,draw=groupb,line width=1.1pt,densely dashed] (0,0) -- (\a:0.943);
    \foreach \a in {52,-68,172} \fill[groupa] (\a:1) circle[radius=0.045];
    \foreach \a in {12,-108,132} \fill[groupb] (\a:1) circle[radius=0.045];
    \draw[<->,line width=0.8pt] (49:1.13) arc[start angle=49,end angle=15,radius=1.13];
    \node at (33:1.74) {\(\varphi_b-\varphi_a\)};
    \fill (0,0) circle[radius=0.03];
    \node[align=center,below] at (0,-1.36) {(b) Two triads};
  \end{scope}
\end{tikzpicture}
    \caption{Projections of \(u_i\) onto the \(x_B\)-\(y_B\) plane at maximum \(r_{\mathcal F_0}\).}
    \label{fig:thrust_arrangement}
\end{figure}
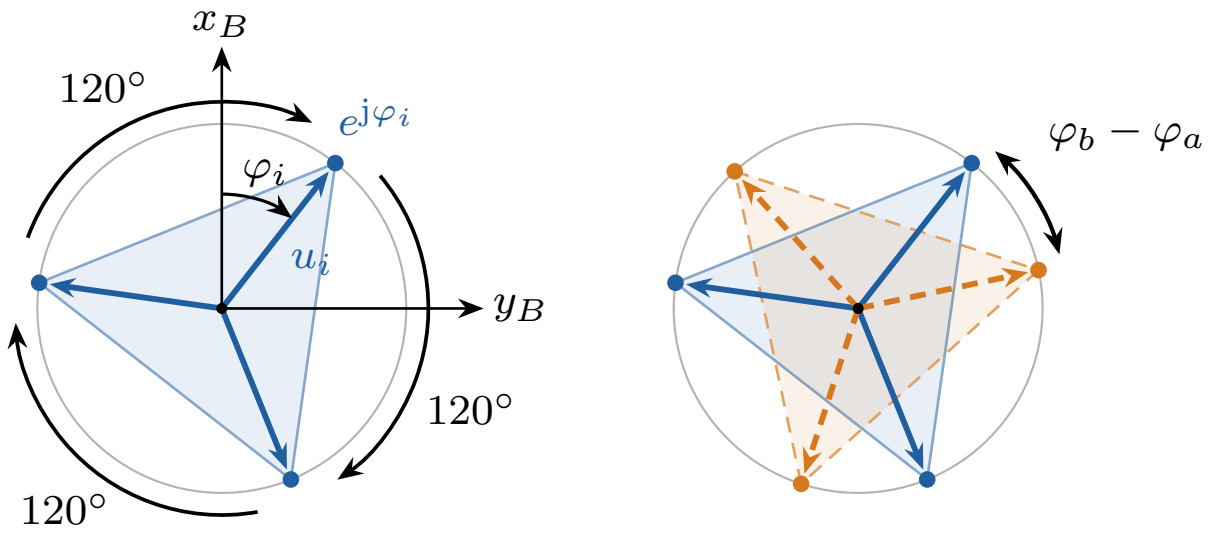

At maximum \(r_{\mathcal F_0}\), Condition~\ref{cond:inclination} fixes the inclination of each \(u_i\). The six directions can differ only in azimuth. We write
\[
    u_i=\begin{bmatrix}
        \tfrac{2\sqrt2}{3}\cos\varphi_i & \tfrac{2\sqrt2}{3}\sin\varphi_i & -\tfrac13
    \end{bmatrix}^\top ,
\]
where \(\varphi_i\) is the angle from the \(x_B\)-axis to the projection of \(u_i\) onto the \(x_B\)-\(y_B\) plane. Condition~\ref{cond:authority_force} requires \(A_fA_f^\top=\sum_{i=1}^{6}u_iu_i^\top\) to be diagonal with equal first and second diagonal entries. Substituting the expression for \(u_i\) gives
\begin{equation}
\begin{aligned}
    \sum_{i=1}^{6}\cos\varphi_i&=0, & \sum_{i=1}^{6}\sin\varphi_i&=0,\\
    \sum_{i=1}^{6}\cos 2\varphi_i&=0, & \sum_{i=1}^{6}\sin 2\varphi_i&=0.
\end{aligned}
    \label{eq:authority_arrangement}
\end{equation}
To find the possible arrangements, we represent each azimuth by a point \(e^{\mathrm j\varphi_i}\) on the unit circle. The four equations in~\eqref{eq:authority_arrangement} then give \(\sum_{i=1}^{6}e^{\mathrm j\varphi_i}=0\) and \(\sum_{i=1}^{6}e^{2\mathrm j\varphi_i}=0\). As shown in Appendix~\ref{app:polynomial}, the polynomial with these six points as roots reduces to
\begin{equation}
    \prod_{i=1}^{6}\left(x-e^{\mathrm j\varphi_i}\right)=x^6+k_3x^3+k_0,
    \label{eq:arrangement_polynomial}
\end{equation}
where \(k_0\) and \(k_3\) are constants. The polynomial in~\eqref{eq:arrangement_polynomial} is quadratic in \(x^3\), with roots \(e^{3\mathrm j\varphi_a}\) and \(e^{3\mathrm j\varphi_b}\). The three cube roots of each form a triad spaced by \(120^\circ\) (Fig.~\ref{fig:thrust_arrangement}(a)). The six azimuths are therefore
\[
    \{\varphi_a,\,\varphi_a+120^\circ,\,\varphi_a+240^\circ\}
    \;\text{ and }\;
    \{\varphi_b,\,\varphi_b+120^\circ,\,\varphi_b+240^\circ\},
\]
leaving two angles, \(\varphi_a\) and \(\varphi_b\), free (Fig.~\ref{fig:thrust_arrangement}(b)). Their difference \(\varphi_b-\varphi_a\) sets the relative orientation of the two triads, while a common change rotates both about \(z_B\).
The triads coincide when \(\varphi_b-\varphi_a\) is a multiple of \(120^\circ\). In practice, however, propeller clearance may restrict the choice of \(\varphi_a\) and \(\varphi_b\) (Section~\ref{subsec:geometric_mechanical_constraints}).

For given \(u_i\), Condition~\ref{cond:orthogonality} imposes \(8\) independent equations on the \(18\) position parameters. There is no separate constraint on \(\lVert p_i\times u_i\rVert_2\). The \(10\) remaining position parameters and the two triad angles give \(12\) free parameters.

\subsubsection{Minimum Singular Value and Condition Number}
\label{subsec:freedom_spectral}
Both bounds require isotropic force allocation (Condition~\ref{cond:force_isotropy}) and force--moment orthogonality (Condition~\ref{cond:orthogonality}), which impose \(5\) and \(8\) independent equations, respectively. Unlike at maximum \(r_{\mathcal F_0}\), the inclinations of the \(u_i\) are not fixed, since Condition~\ref{cond:force_isotropy} only requires equal force gain in every direction. The two bounds differ in what they require of the moment arms \(\lVert p_i\times u_i\rVert_2\). Since \(p_i\times u_i\) is perpendicular to \(u_i\) and \(\lVert u_i\rVert_2=1\),~\eqref{eq:allocation_blocks} gives
\[
    \lVert a_{\tau,i}\rVert_2^2=\lVert p_i\times u_i\rVert_2^2+\kappa_i^2,\qquad
    \lVert p_i\times u_i\rVert_2^2=\ell_i^2-(p_i^\top u_i)^2.
\]

For \(N_p=6\) at maximum \(\sigma_{\min}(\bar A)\), Condition~\ref{cond:minimum_moment} requires each eigenvalue of \(A_\tau A_\tau^\top\) to be at least \(2\). This inequality adds no equality constraint, leaving \(17\) free parameters. Since the trace of \(A_\tau A_\tau^\top\) is then at least \(6\),
\begin{equation}
    \sum_{i=1}^{6}\lVert p_i\times u_i\rVert_2^2\geq6-\sum_{i=1}^{6}\kappa_i^2.
    \label{eq:isotropic_moment_arm}
\end{equation}
At minimum \(C(\bar A)\), Condition~\ref{cond:moment_isotropy} replaces this inequality with \(6\) equations, leaving \(11\) free parameters. By~\eqref{eq:spectral_wrench_isotropy}, \(AA^\top=2I_6\), so \(1+\lVert a_{\tau,i}\rVert_2^2=2\) for every rotor, which gives
\begin{equation}
    \lVert p_i\times u_i\rVert_2=\sqrt{1-\kappa_i^2},\qquad i=1,\ldots,6.
    \label{eq:equal_moment_arms}
\end{equation}

For \(\ell_i\leq1\) and \(\kappa_i=0\), each term in~\eqref{eq:isotropic_moment_arm} is at most \(1\) while their sum is at least \(6\), so every term equals \(1\). Hence, \(\ell_i=1\) and \(p_i^\top u_i=0\) for every rotor, \(A_\tau A_\tau^\top=2I_3\), and maximizing \(\sigma_{\min}(\bar A)\) also minimizes \(C(\bar A)\). For \(\kappa_i>0\),~\eqref{eq:isotropic_moment_arm} only requires each term to lie between \(1-\sum_j\kappa_j^2\) and \(1\), whereas~\eqref{eq:equal_moment_arms} fixes every term at \(1-\kappa_i^2\). The two objectives therefore differ only through \(\kappa_i\). Since \(\kappa_i\) is typically small, both are expected to yield similar designs in practice.

\subsubsection{Hover Effort}
\label{subsec:freedom_hover}
Under Condition~\ref{cond:alignment}, all \(u_i\) align with \(f_h\), fixing the \(12\) orientation angles. Since all six rotors produce equal thrust, hover moment balance requires the rotor centroid to lie on the line through \(O_B\) parallel to \(f_h\). This fixes two of the \(18\) position parameters, leaving \(16\) free. These arrangements include the coplanar layout of a conventional multirotor, and none is \ac{fa}, since \(\operatorname{rank}(A)\leq4\) under Condition~\ref{cond:alignment}.

\section{Comparative Design Study}
\label{sec:comparative_design_study}

We now validate the analytical results of Section~\ref{sec:analytical_bounds} numerically. Each of the four objectives is optimized under the same actuator limits and feasibility constraints, and the resulting designs are compared with the predicted bounds, objective values, and geometry.

\subsection{Numerical Setup and Performance Benchmarks}
\label{subsec:comparative_numerical_procedure}

The study considers a hexrotor, which has the minimum number of rotors required for full actuation. The rotors are identical and unidirectional, with normalized thrust bounds \(0\leq\mu_i\leq1\) and reaction-torque-to-thrust ratio \(\kappa=0.03\). To satisfy~\eqref{eq:spin_balance}, three rotors spin in each direction. We number them such that \(s_i=+1\) for \(i=1,2,3\) and \(s_i=-1\) for \(i=4,5,6\).

We solve the minimization problem~\eqref{eq:review_level_design_problem} separately for each of the four objectives analyzed in Section~\ref{sec:analytical_bounds},
\begin{equation}
\begin{aligned}
    J_{\mathrm F} &= -r_{\mathcal F_0}(f_h), &
    J_{\sigma} &= -\sigma_{\min}(\bar A),\\
    J_{\mathrm C} &= C(\bar A), &
    J_{\mathrm h} &= \lVert\mu_h\rVert_2^2.
\end{aligned}
\label{eq:comparative_objectives}
\end{equation}
Each resulting configuration is evaluated using all four measures and compared with the analytical results in Table~\ref{tab:values_at_bounds}.

The unrestricted parameterization \(\mathcal P_1\) assigns \((\ell_i,\gamma_i,\eta_i,\alpha_i,\beta_i)\) independently to each rotor, with \(0.3\leq\ell_i\leq1\), \(\gamma_i,\alpha_i\in[-\pi,\pi]\), and \(\eta_i,\beta_i\in[-\pi/2,\pi/2]\). To fix the overall scale and remove the yaw redundancy, one reference rotor is placed at \((\ell,\gamma)=(1,0)\), which leaves \(28\) of the \(30\) geometric parameters as design variables. Reference rotors of positive and negative spin are both considered. Rotor centres are separated by at least \(0.3\).

Full actuation is enforced by \(\sigma_{\min}(\bar A)\geq10^{-4}\). Hover feasibility requires \(0\leq\mu_{h,i}\leq1\) and \(\|A\mu_h-w_h\|_\infty\leq10^{-8}\).

The problems are solved in MATLAB R2024b using sequential quadratic programming (SQP). For each objective and reference rotor, \(16\) randomized starting points are used, and the best feasible solution is retained. Each run allows up to \(350\) iterations and \(12{,}000\) function evaluations, with a constraint tolerance of \(10^{-6}\). Computations were performed on a Windows 11 workstation with an Intel Core i9-10900K processor and 32~GB of RAM, using up to $10$ parallel workers.

\subsection{Objective-Dependent Unrestricted Designs}
\label{subsec:objective_dependent_designs}

Table~\ref{tab:objective_cross_evaluation} compares the four optimal configurations over \(\mathcal P_1\). Each configuration matches its respective analytical bound, and the remaining objective values agree with the predictions in Table~\ref{tab:values_at_bounds}.

\begin{table}[!htpb]
    \caption{Cross-evaluation of the objective-dependent \(\mathcal P_1\) designs.}
    \label{tab:objective_cross_evaluation}
    \centering
    \footnotesize
    \renewcommand{\arraystretch}{1.12}
    \setlength{\tabcolsep}{2.5pt}
    \begin{tabular*}{\columnwidth}{@{\extracolsep{\fill}}lcccc@{}}
        \toprule
        Objective
        & \(r_{\mathcal F_0}\,\uparrow\)
        & \(\sigma_{\min}\,\uparrow\)
        & \(C\,\downarrow\)
        & \(\|\mu_h\|_2^2\,\downarrow\) \\
        \midrule
        \(J_{\mathrm F}\)
        & 0.816 & 0.301 & 5.462 & 1.5 \\
        \(J_{\sigma}\)
        & 0.023 & 1.414 & 1 & 0.5 \\
        \(J_{\mathrm C}\)
        & \(1.98\times10^{-5}\) & 1.414 & 1 & 0.5 \\
        \(J_{\mathrm h}\)
        & \(2\times10^{-4}\) & \(8.69\times10^{-4}\) & 2818.425 & 0.167 \\
        \bottomrule
    \end{tabular*}
\end{table}

As predicted in Table~\ref{tab:values_at_bounds}, the \(J_{\mathrm F}\) design has \(\lVert\mu_h\rVert_2^2=1.5\), three times the \(0.5\) of the \(J_{\sigma}\) and \(J_{\mathrm C}\) designs. Its \(C=5.462\) satisfies the analytical bound \(C\geq2\).

Both the \(J_{\sigma}\) and \(J_{\mathrm C}\) designs achieve isotropy, with respective \(r_{\mathcal F_0}\) values of \(0.023\) and \(1.98\times10^{-5}\). Both fall below \(1/\sqrt{3}\), consistent with the analytical result in Section~\ref{subsec:values_spectral} that isotropic designs cannot maximize \(r_{\mathcal F_0}(f_h)\).

The \(J_{\mathrm h}\) design approaches the analytical bound on \(\lVert\mu_h\rVert_2^2\). As predicted in Section~\ref{subsec:values_hover}, \(A\) approaches rank deficiency, with both \(\sigma_{\min}\) and \(r_{\mathcal F_0}\) approaching zero.

\subsection{Authority-Effort Trade-off}
\label{subsec:authority_effort_tradeoff}

\begin{figure}[!htpb]
    \centering
    \includegraphics[width=\linewidth]{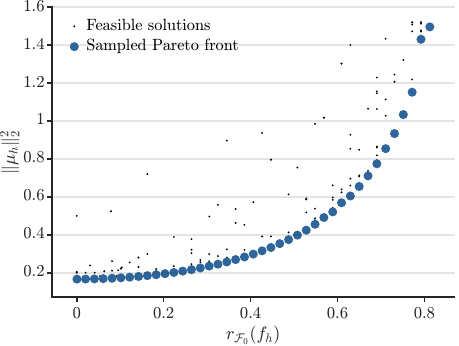}
    \caption{Trade-off between \(r_{\mathcal F_0}(f_h)\) and \(\lVert\mu_h\rVert_2^2\).}
    \label{fig:authority_effort_tradeoff}
\end{figure}

As shown in Section~\ref{subsec:values_at_bounds}, the bounds on \(r_{\mathcal F_0}\) and \(\lVert\mu_h\rVert_2^2\) cannot be reached together. For a prescribed minimum radius \(r_0\), we solve
\begin{equation}
\begin{aligned}
    \underset{\chi\in\mathcal D}{\operatorname{minimize}}
    \quad & \lVert\mu_h\rVert_2^2\\
    \text{subject to}\quad & r_{\mathcal F_0}(f_h)\geq r_0,
\end{aligned}
\label{eq:comparative_pareto_problem}
\end{equation}
over \(\mathcal P_1\) for \(41\) values of \(r_0\). The black points in Fig.~\ref{fig:authority_effort_tradeoff} represent feasible solutions obtained from different initial configurations and values of \(r_0\). The blue points identify the nondominated solutions within this sample.

Fig.~\ref{fig:authority_effort_tradeoff} shows that a small reduction in \(r_{\mathcal F_0}\) near its maximum substantially reduces \(\lVert\mu_h\rVert_2^2\). Interpolation along the sampled curve shows that retaining \(80\%\) of the maximum \(r_{\mathcal F_0}\) reduces \(\lVert\mu_h\rVert_2^2\) by \(56\%\). Unless a task requires the full force authority, a design in this region therefore offers a better compromise than either extreme, which sacrifices most of one objective for a small gain in the other.

\begin{figure}[!t]
    \centering
    \subfloat[\(u_i\) for \(J_{\mathrm F}\).\label{fig:diversity_thrust_F}]{%
        \includegraphics[width=0.41\columnwidth]{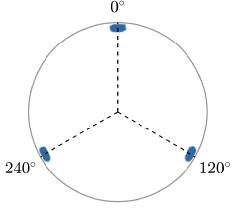}}
    \hfill
    \subfloat[\(u_i\) for \(J_{\sigma}\) \& \(J_{\mathrm C}\).\label{fig:diversity_thrust_iso}]{%
        \includegraphics[width=0.41\columnwidth]{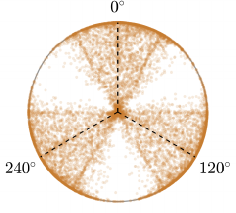}}

    \vspace{2pt}
    \subfloat[\(p_i\) relative to \(u_i\) for \(J_{\mathrm F}\).\label{fig:diversity_arm_F}]{%
        \includegraphics[width=0.41\columnwidth]{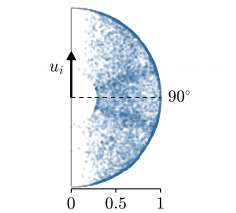}}
    \hfill
    \subfloat[\(p_i\) relative to \(u_i\) for \(J_{\sigma}\) \& \(J_{\mathrm C}\).\label{fig:diversity_arm_iso}]{%
        \includegraphics[width=0.41\columnwidth]{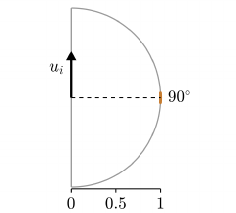}}

    \vspace{2pt}
    \subfloat[Deviation \(\Delta_\varphi\) from two \(120^\circ\) triads.\label{fig:diversity_triads}]{%
        \includegraphics[width=0.94\columnwidth]{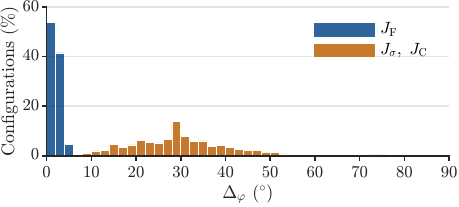}}

    \vspace{2pt}
    \subfloat[Deviation \(\Delta_\perp\) of the angle between \(p_i\) and \(u_i\) from \(90^\circ\).\label{fig:diversity_perpendicular}]{%
        \includegraphics[width=0.94\columnwidth]{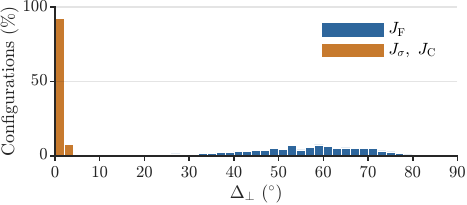}}
    \caption{(a, b) Horizontal projections of \(u_i\), (c, d) \(p_i\) relative to \(u_i\), and (e, f) distributions of \(\Delta_\varphi\) and \(\Delta_\perp\) for the optimal \(\mathcal P_1\) configurations.}
    \label{fig:geometric_diversity}
\end{figure}

\subsection{Geometric Diversity of Optimal Configurations}
\label{subsec:geometric_diversity}

Section~\ref{subsec:geometric_freedom} shows that different rotor configurations can attain the same performance bound. To validate this prediction, additional searches over \(\mathcal P_1\) collected \(1000\) distinct configurations for each of \(J_{\mathrm F}\), \(J_{\sigma}\), and \(J_{\mathrm C}\), with objective values within \(10^{-3}\) of the analytical bound. Fig.~\ref{fig:geometric_diversity} shows the thrust directions and rotor positions of all configurations.

To compare the thrust directions, we define \(\Delta_\varphi\) as the largest deviation of the azimuths \(\varphi_i\) from the closest arrangement of two triads, each with \(120^\circ\) spacing (Fig.~\ref{fig:thrust_arrangement}). We compare the rotor positions through the moment arms \(\lVert p_i\times u_i\rVert_2\) and through \(\Delta_\perp\), the largest deviation of the angle \(\cos^{-1}(p_i^\top u_i/\ell_i)\) from \(90^\circ\). The residuals \(\varepsilon_{\mathrm f}=\|A_fA_f^\top -2I_3\|_F\) and \(\varepsilon_A=\|AA^\top -2I_6\|_F\) measure the deviation from isotropic force and full-wrench allocation. Table~\ref{tab:geometric_diversity} reports the ranges of \(\Delta_\varphi\) and \(\lVert p_i\times u_i\rVert_2\) and the maximum values of \(\varepsilon_{\mathrm f}\) and \(\varepsilon_A\).

\begin{table}[!htpb]
\caption{Geometric diversity of the optimal \(\mathcal P_1\) configurations.}
\label{tab:geometric_diversity}
\centering
\footnotesize
\renewcommand{\arraystretch}{1.12}
\setlength{\tabcolsep}{2pt}
\begin{tabular*}{\columnwidth}{@{\extracolsep{\fill}}lcccc@{}}
\toprule
Objective
& \(\Delta_\varphi\)
& \(\lVert p_i\times u_i\rVert_2\)
& \(\varepsilon_{\mathrm f}^{\max}\)
& \(\varepsilon_A^{\max}\) \\
\midrule
\(J_{\mathrm F}\)
& \([0.04^\circ, 5.73^\circ]\)
& \([0, 1]\)
& 1.643
& 3.733 \\
\(J_{\sigma}\)
& \([6.1^\circ, 74.14^\circ]\)
& \([0.998, 1]\)
& \(4.77\times10^{-3}\)
& \(8\times10^{-3}\) \\
\(J_{\mathrm C}\)
& \([2.49^\circ, 74.15^\circ]\)
& \([0.998, 1]\)
& \(2.62\times10^{-3}\)
& \(5.79\times10^{-3}\) \\
\bottomrule
\end{tabular*}
\end{table}

For \(J_{\mathrm F}\), the maximum deviation \(\Delta_\varphi\) is \(5.73^\circ\) across all \(1000\) configurations (Fig.~\ref{fig:geometric_diversity}(e)). Fig.~\ref{fig:geometric_diversity}(a) shows the thrust directions from above after aligning each triad with the dashed lines. The observed values of \(\varepsilon_{\mathrm f}\) range from \(1.602\) to \(1.643\), consistent with the analytical value of \(1.633\) from Condition~\ref{cond:authority_force}. The rotor positions \(p_i\) vary between configurations, with \(\lVert p_i\times u_i\rVert_2\) spanning the full range from \(0\) to \(1\) (Fig.~\ref{fig:geometric_diversity}(c)).

For \(J_{\sigma}\) and \(J_{\mathrm C}\), the maximum deviation \(\Delta_\perp\) is \(3.4^\circ\) across all \(2000\) configurations (Fig.~\ref{fig:geometric_diversity}(f)), consistent with \(p_i^\top u_i=0\) in Section~\ref{subsec:freedom_spectral}. Fig.~\ref{fig:geometric_diversity}(d) shows \(p_i\) relative to \(u_i\), with every rotor close to \(90^\circ\). The observed values of \(\varepsilon_A\) are at most \(8\times10^{-3}\), consistent with \(AA^\top=2I_6\) from~\eqref{eq:spectral_wrench_isotropy}, and \(\lVert p_i\times u_i\rVert_2\) ranges from \(0.998\) to \(1\), as predicted by~\eqref{eq:isotropic_moment_arm} and~\eqref{eq:equal_moment_arms}. The thrust directions vary between configurations, with \(\Delta_\varphi\) reaching \(74.15^\circ\) (Fig.~\ref{fig:geometric_diversity}(b)).

\subsection{Symmetry-Based Reduced Parameterizations}
\label{subsec:reduced_parameterizations}

Section~\ref{subsec:geometric_freedom} shows that many geometric parameters remain free at each performance bound. We therefore investigate whether the same bounds can be attained with fewer design variables by imposing symmetry and shared rotor angles, as discussed in Section~\ref{subsec:design_variables_parameterization}. We consider two reduced parameterizations, both with \(\ell_i=1\).

The spatial parameterization \(\mathcal P_2\) divides the rotors into two groups of three with opposite spin directions. Within a group, the arms are spaced \(120^\circ\) apart and the rotors share \(\eta_i\), \(\alpha_i\), and \(\beta_i\), so their thrust directions share \(\zeta_i\) (Section~\ref{subsec:values_at_bounds}) and form a triad, as in Fig.~\ref{fig:thrust_arrangement}(a). For \(k\in\{0,1,2\}\), the first group has \(\gamma_{k+1}=2\pi k/3\), \(\eta_{k+1}=\eta_s\), and angles \((\alpha_+,\beta_+)\), while the second, offset in azimuth by \(\delta\) and with the opposite arm elevation, has \(\gamma_{k+4}=2\pi k/3+\delta\), \(\eta_{k+4}=-\eta_s\), and angles \((\alpha_-,\beta_-)\). This leaves six variables, \((\delta,\eta_s,\alpha_+,\beta_+,\alpha_-,\beta_-)\).

The planar parameterization \(\mathcal P_3\) keeps the coplanar, uniformly spaced arms of a conventional hexrotor and varies only the rotor tilt, so a standard hexrotor frame can be made \ac{fa} without redesigning the airframe. It is obtained from \(\mathcal P_2\) by setting \(\delta=\pi/3\), \(\eta_s=0\), \(\alpha_+=-\alpha_-=\alpha\), and \(\beta_+=\beta_-=\beta\), which leaves two variables, \((\alpha,\beta)\), as in the two-angle hexrotor parameterizations of~\cite{Rajappa2015,Rashad2017,Jiang2017}. Hence, \(\mathcal P_3\subset\mathcal P_2\subset\mathcal P_1\), with \(2\), \(6\), and \(28\) variables, respectively.

Table~\ref{tab:parameterization_comparison} compares the optimized performance. \(\mathcal P_2\) matches all four analytical bounds with six variables. \(\mathcal P_3\) matches the bounds on \(r_{\mathcal F_0}\) and \(\lVert\mu_h\rVert_2^2\), whereas its \(\sigma_{\min}\) is \(12.1\%\) below the bound and its \(C\) is \(37.3\%\) above it. The corresponding configurations and force sets are shown in Tables~\ref{tab:objective_dependent_designs} and~\ref{tab:planar_designs}, where the cones indicate the thrust directions \(u_i\) and the blue and orange discs mark rotors with \(s_i=+1\) and \(s_i=-1\), respectively.

\begin{table}[!htpb]
    \caption{Optimized value of each objective under the three geometric parameterizations.}
    \label{tab:parameterization_comparison}
    \centering
    \footnotesize
    \renewcommand{\arraystretch}{1.12}
    \setlength{\tabcolsep}{2pt}
    \begin{tabular*}{\columnwidth}{@{\extracolsep{\fill}}lcccc@{}}
        \toprule
        Parameterization
        & \(r_{\mathcal F_0}\,\uparrow\)
        & \(\sigma_{\min}\,\uparrow\)
        & \(C\,\downarrow\)
        & \(\|\mu_h\|_2^2\,\downarrow\) \\
        \midrule
        \(\mathcal P_1\)
        & 0.816 & 1.414 & 1 & 0.167 \\
        \(\mathcal P_2\)
        & 0.816 & 1.414 & 1 & 0.167 \\
        \(\mathcal P_3\)
        & 0.816 & 1.243 & 1.373 & 0.167 \\
        \bottomrule
    \end{tabular*}
\end{table}

For \(J_{\mathrm F}\), the two triads of Fig.~\ref{fig:thrust_arrangement}(b) are offset by \(27^\circ\) in the \(\mathcal P_2\) design of Table~\ref{tab:objective_dependent_designs}. The \(\mathcal P_3\) design of Table~\ref{tab:planar_designs} has \((\alpha,\beta)=(-70.53^\circ,-0.02^\circ)\), as expected, since \(\alpha=-\cos^{-1}(1/3)\) and \(\beta=0\) satisfy Conditions~\ref{cond:inclination}--\ref{cond:orthogonality}. In this design, rotors on opposite arms, such as rotors 1 and 5, have the same \(u_i\) but different \(p_i\), so the two triads coincide.

For \(J_{\sigma}\) and \(J_{\mathrm C}\), \(\mathcal P_2\) attains both bounds, whereas \(\mathcal P_3\) does not. In \(\mathcal P_3\), the optimal values of \(\alpha\) are \(45.87^\circ\) and \(45.85^\circ\), with \(\beta=0^\circ\). Isotropic force allocation would require \(\zeta_i=54.7^\circ\), but at this angle the planar arms produce a larger moment about \(z_B\) than about \(x_B\) and \(y_B\). A smaller \(\alpha\) balances the moments but reduces the horizontal force, so \(\mathcal P_3\) cannot reach either bound. The elevated arms of \(\mathcal P_2\) remove this conflict.

For \(J_{\mathrm h}\), all \(u_i\) align with \(f_h\), as required by Condition~\ref{cond:alignment}. In \(\mathcal P_2\), the dihedral angles cancel the arm elevations of \(\pm24.37^\circ\), while in \(\mathcal P_3\), \((\alpha,\beta)=(0^\circ,0^\circ)\).

The force sets in Tables~\ref{tab:objective_dependent_designs} and~\ref{tab:planar_designs} show where each objective places \(f_h\) within \(\mathcal F_0\). For \(J_{\mathrm F}\), \(\mu_{h,i}=1/2\), so \(f_h\) lies at the centre of \(\mathcal F_0\), which gives the largest margin about hover. For \(J_\sigma\) and \(J_{\mathrm C}\), \(\mathcal F_0\) can be large, but \(f_h\) lies near its upper vertex, leaving a small \(r_{\mathcal F_0}(f_h)\). For \(J_{\mathrm h}\), \(\mathcal F\) and \(\mathcal F_0\) collapse to a segment along \(f_h\). In \(\mathcal P_3\), opposite rotors share \(u_i\) when \(\beta=0\), so \(\mathcal F\) is a parallelepiped spanned by three \(u_i\), and equal \(\mu_i\) on opposite rotors cancel their moments, giving \(\mathcal F_0=\mathcal F\) for every objective.

\begin{table*}[!p]
    \caption{Objective-dependent \(\mathcal P_2\) geometries and force sets.}
    \label{tab:objective_dependent_designs}
    \centering
    \small
    \renewcommand{\arraystretch}{1.12}
    \setlength{\tabcolsep}{2pt}
    \begin{tabular*}{\textwidth}{@{\extracolsep{\fill}}
        >{\raggedright\arraybackslash}m{2.20cm}
        >{\centering\arraybackslash}m{2.15cm}
        >{\centering\arraybackslash}m{6.45cm}
        >{\centering\arraybackslash}m{6.60cm}@{}}
        \toprule
        Objective & \(\mathcal P_2\) variables & Configuration & Force sets \\
        \midrule
        \textit{Force authority}\newline \((J_{\mathrm F})\) &
        \begin{tabular}[c]{@{}l@{\quad}r@{}}
            \(\delta\) & \(86.95^\circ\) \\
            \(\eta_s\) & \(37.42^\circ\) \\
            \(\alpha_+\) & \(-131.36^\circ\) \\
            \(\beta_+\) & \(-65.34^\circ\) \\
            \(\alpha_-\) & \(131.36^\circ\) \\
            \(\beta_-\) & \(65.34^\circ\)
        \end{tabular} &
        \begin{minipage}[c][4.50cm][c]{\linewidth}
            \centering
            \includegraphics[width=\linewidth,height=4.25cm,keepaspectratio]{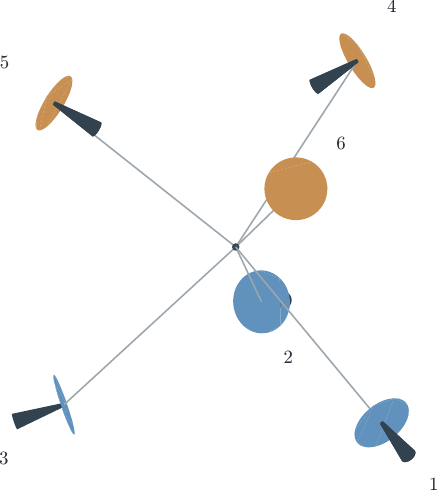}
        \end{minipage} &
        \begin{minipage}[c][4.50cm][c]{\linewidth}
            \centering
            \includegraphics[width=\linewidth,height=4.25cm,keepaspectratio]{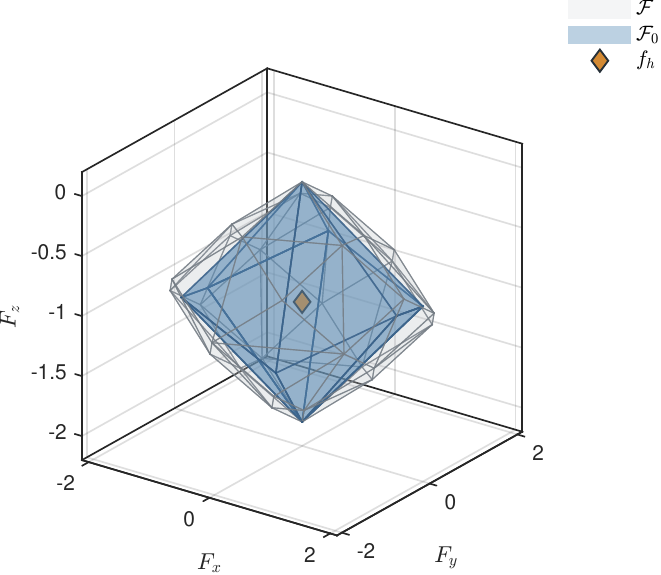}
        \end{minipage} \\
        \midrule
        \textit{Minimum singular value}\newline \((J_{\sigma})\) &
        \begin{tabular}[c]{@{}l@{\quad}r@{}}
            \(\delta\) & \(41.36^\circ\) \\
            \(\eta_s\) & \(-34.17^\circ\) \\
            \(\alpha_+\) & \(70.21^\circ\) \\
            \(\beta_+\) & \(-0.89^\circ\) \\
            \(\alpha_-\) & \(-20.86^\circ\) \\
            \(\beta_-\) & \(0.32^\circ\)
        \end{tabular} &
        \begin{minipage}[c][4.50cm][c]{\linewidth}
            \centering
            \includegraphics[width=\linewidth,height=4.25cm,keepaspectratio]{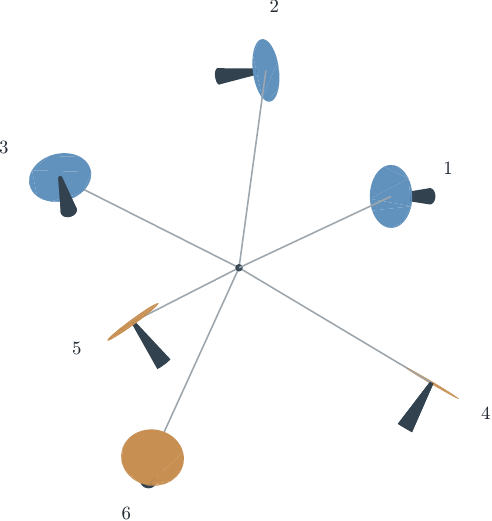}
        \end{minipage} &
        \begin{minipage}[c][4.50cm][c]{\linewidth}
            \centering
            \includegraphics[width=\linewidth,height=4.25cm,keepaspectratio]{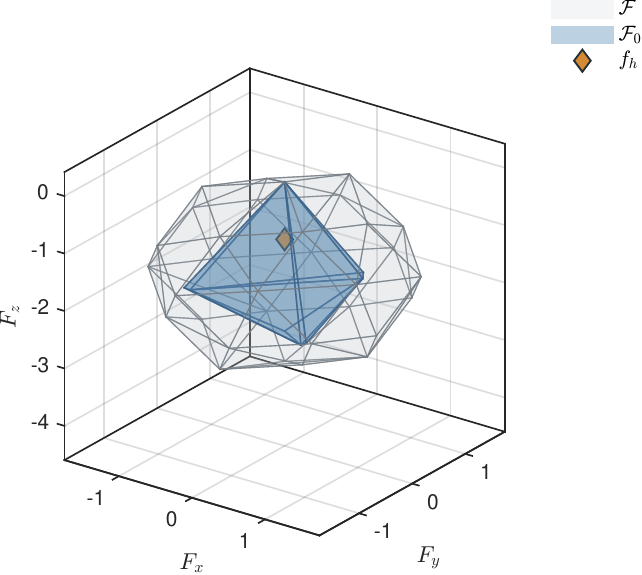}
        \end{minipage} \\
        \midrule
        \textit{Condition number}\newline \((J_{\mathrm C})\) &
        \begin{tabular}[c]{@{}l@{\quad}r@{}}
            \(\delta\) & \(34.49^\circ\) \\
            \(\eta_s\) & \(32.84^\circ\) \\
            \(\alpha_+\) & \(48.47^\circ\) \\
            \(\beta_+\) & \(1.78^\circ\) \\
            \(\alpha_-\) & \(-41.67^\circ\) \\
            \(\beta_-\) & \(-1.57^\circ\)
        \end{tabular} &
        \begin{minipage}[c][4.50cm][c]{\linewidth}
            \centering
            \includegraphics[width=\linewidth,height=4.25cm,keepaspectratio]{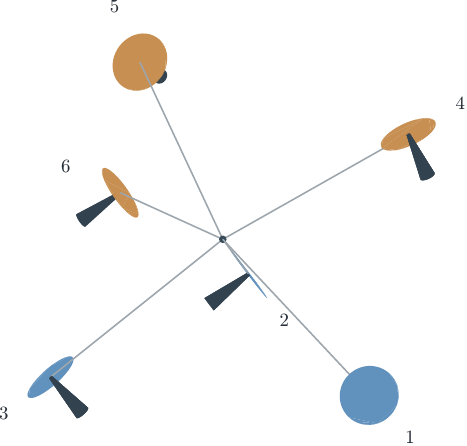}
        \end{minipage} &
        \begin{minipage}[c][4.50cm][c]{\linewidth}
            \centering
            \includegraphics[width=\linewidth,height=4.25cm,keepaspectratio]{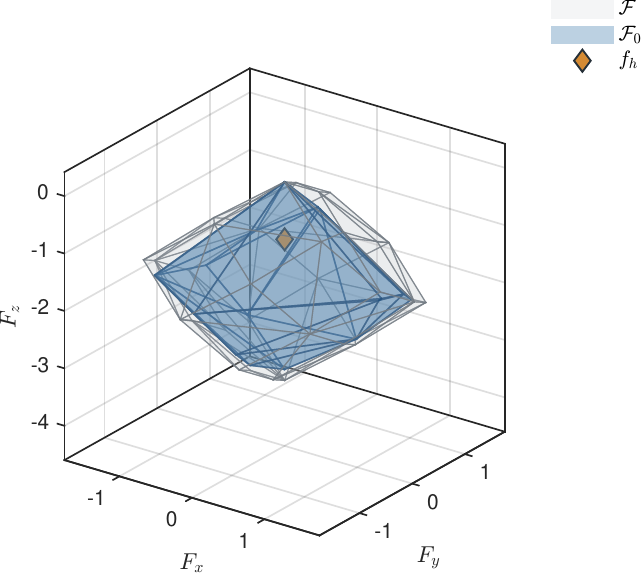}
        \end{minipage} \\
        \midrule
        \textit{Hover effort}\newline \((J_{\mathrm h})\) &
        \begin{tabular}[c]{@{}l@{\quad}r@{}}
            \(\delta\) & \(10.64^\circ\) \\
            \(\eta_s\) & \(-24.37^\circ\) \\
            \(\alpha_+\) & \(0^\circ\) \\
            \(\beta_+\) & \(24.37^\circ\) \\
            \(\alpha_-\) & \(0^\circ\) \\
            \(\beta_-\) & \(-24.37^\circ\)
        \end{tabular} &
        \begin{minipage}[c][4.50cm][c]{\linewidth}
            \centering
            \includegraphics[width=\linewidth,height=4.25cm,keepaspectratio]{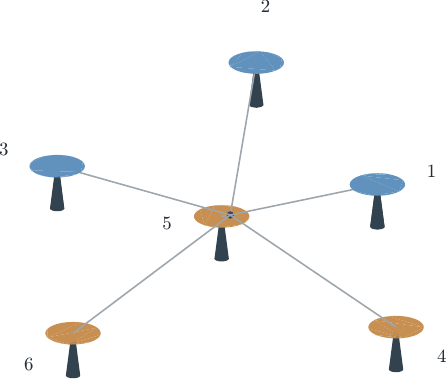}
        \end{minipage} &
        \begin{minipage}[c][4.50cm][c]{\linewidth}
            \centering
            \includegraphics[width=\linewidth,height=4.25cm,keepaspectratio]{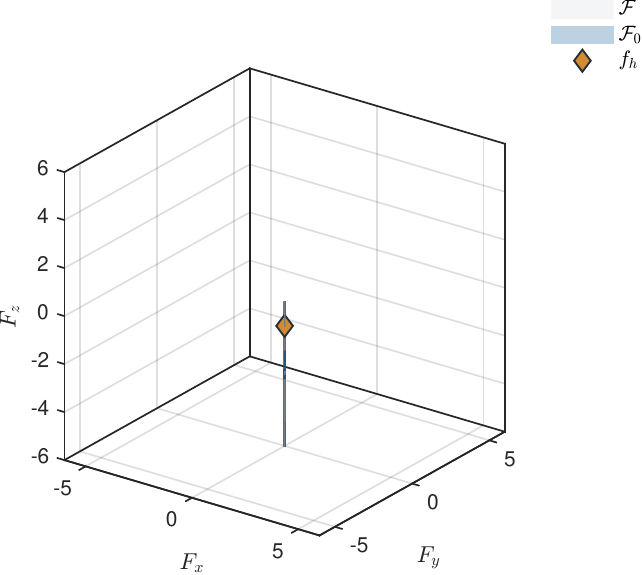}
        \end{minipage} \\
        \bottomrule
    \end{tabular*}
\end{table*}

\begin{table*}[!p]
    \caption{Objective-dependent \(\mathcal P_3\) geometries and force sets.}
    \label{tab:planar_designs}
    \centering
    \small
    \renewcommand{\arraystretch}{1.12}
    \setlength{\tabcolsep}{2pt}
    \begin{tabular*}{\textwidth}{@{\extracolsep{\fill}}
        >{\raggedright\arraybackslash}m{2.20cm}
        >{\centering\arraybackslash}m{2.15cm}
        >{\centering\arraybackslash}m{6.45cm}
        >{\centering\arraybackslash}m{6.60cm}@{}}
        \toprule
        Objective & \(\mathcal P_3\) variables & Configuration & Force sets \\
        \midrule
        \textit{Force authority}\newline \((J_{\mathrm F})\) &
        \begin{tabular}[c]{@{}l@{\quad}r@{}}
            \(\alpha\) & \(-70.53^\circ\) \\
            \(\beta\) & \(-0.02^\circ\)
        \end{tabular} &
        \begin{minipage}[c][4.50cm][c]{\linewidth}
            \centering
            \includegraphics[width=\linewidth,height=4.25cm,keepaspectratio]{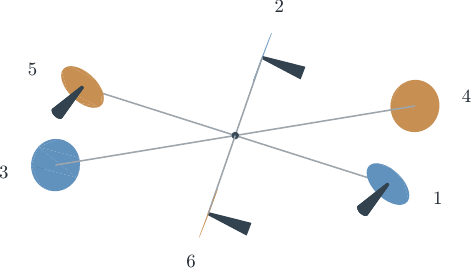}
        \end{minipage} &
        \begin{minipage}[c][4.50cm][c]{\linewidth}
            \centering
            \includegraphics[width=\linewidth,height=4.25cm,keepaspectratio]{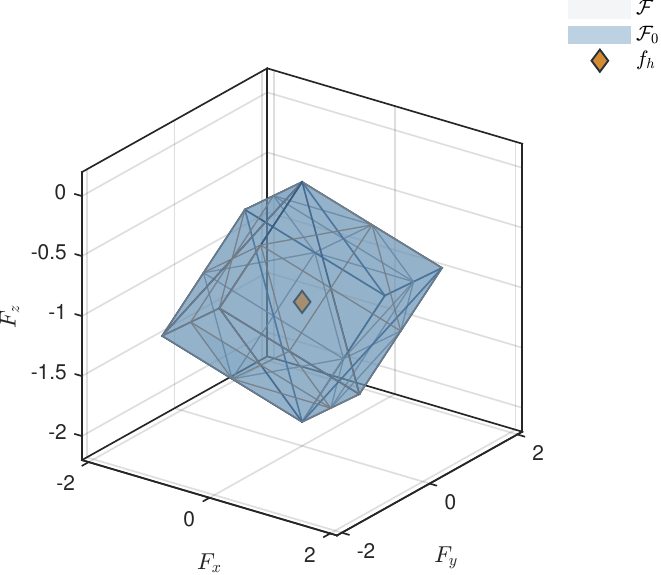}
        \end{minipage} \\
        \midrule
        \textit{Minimum singular value}\newline \((J_{\sigma})\) &
        \begin{tabular}[c]{@{}l@{\quad}r@{}}
            \(\alpha\) & \(45.87^\circ\) \\
            \(\beta\) & \(0^\circ\)
        \end{tabular} &
        \begin{minipage}[c][4.50cm][c]{\linewidth}
            \centering
            \includegraphics[width=\linewidth,height=4.25cm,keepaspectratio]{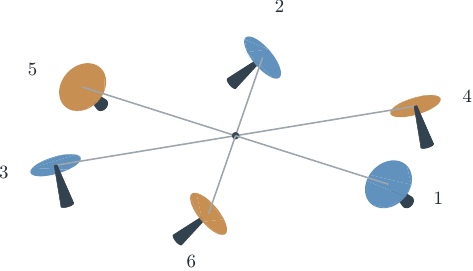}
        \end{minipage} &
        \begin{minipage}[c][4.50cm][c]{\linewidth}
            \centering
            \includegraphics[width=\linewidth,height=4.25cm,keepaspectratio]{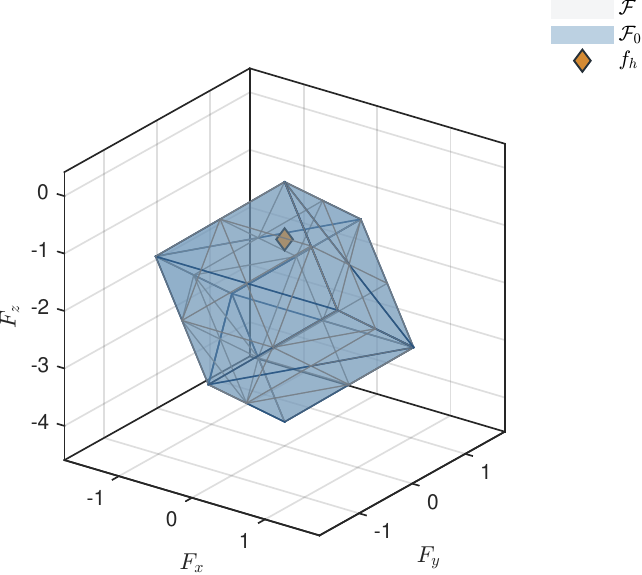}
        \end{minipage} \\
        \midrule
        \textit{Condition number}\newline \((J_{\mathrm C})\) &
        \begin{tabular}[c]{@{}l@{\quad}r@{}}
            \(\alpha\) & \(45.85^\circ\) \\
            \(\beta\) & \(0^\circ\)
        \end{tabular} &
        \begin{minipage}[c][4.50cm][c]{\linewidth}
            \centering
            \includegraphics[width=\linewidth,height=4.25cm,keepaspectratio]{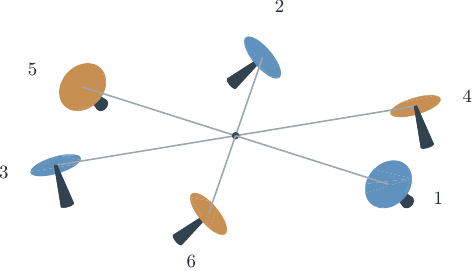}
        \end{minipage} &
        \begin{minipage}[c][4.50cm][c]{\linewidth}
            \centering
            \includegraphics[width=\linewidth,height=4.25cm,keepaspectratio]{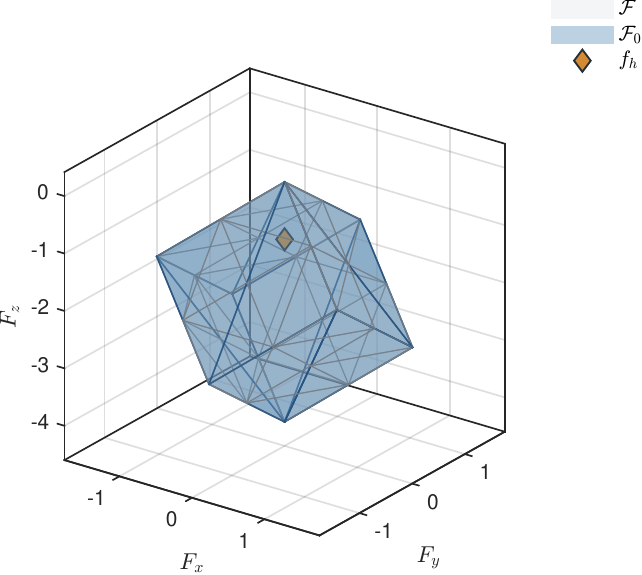}
        \end{minipage} \\
        \midrule
        \textit{Hover effort}\newline \((J_{\mathrm h})\) &
        \begin{tabular}[c]{@{}l@{\quad}r@{}}
            \(\alpha\) & \(0^\circ\) \\
            \(\beta\) & \(0^\circ\)
        \end{tabular} &
        \begin{minipage}[c][4.50cm][c]{\linewidth}
            \centering
            \includegraphics[width=\linewidth,height=4.25cm,keepaspectratio]{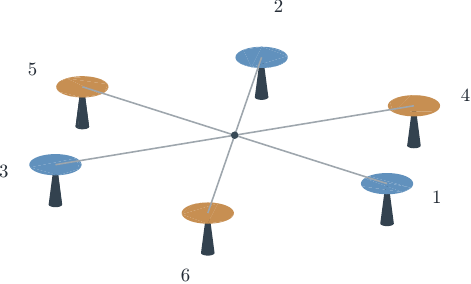}
        \end{minipage} &
        \begin{minipage}[c][4.50cm][c]{\linewidth}
            \centering
            \includegraphics[width=\linewidth,height=4.25cm,keepaspectratio]{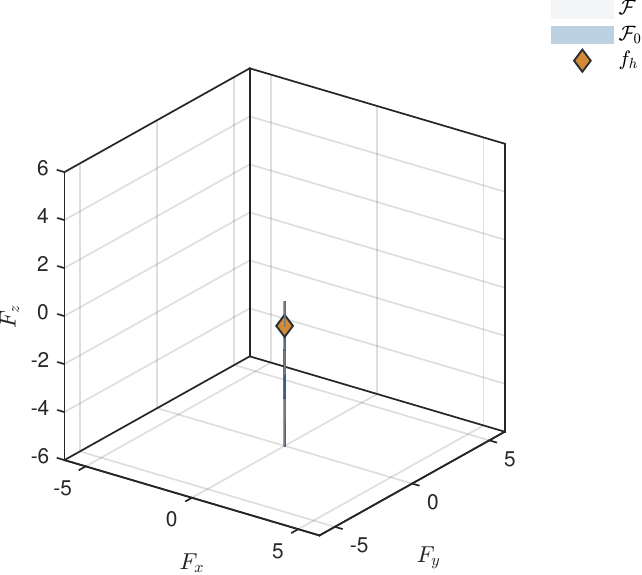}
        \end{minipage} \\
        \bottomrule
    \end{tabular*}
\end{table*}

\section{Conclusion}
\label{sec:conclusion}

This paper organized the design optimization literature on fixed-configuration \ac{fa} multirotors under a unified problem formulation. It then derived performance bounds and optimality conditions for four design objectives. For the hexrotor, maximum force authority requires equally inclined thrust directions arranged in two triads, isotropic allocation requires thrust directions perpendicular to the arms, and minimum hover effort requires aligned thrust directions, which leads to rank deficiency. No single design is therefore optimal for all objectives, while the minimum singular value and condition number differ only through the reaction torque.

The optimized designs confirmed these conditions and showed that a moderate reduction in force authority substantially lowers hover effort. They also showed that many geometries share the same optimal performance. This geometric freedom allows a symmetric parameterization with six variables to match the unrestricted designs, and a planar hexrotor with two variables to reach maximum force authority by canting its rotors.

Future work should extend the force-authority bound to more than six rotors and incorporate aerodynamic interactions, airframe mass, motor-propeller characteristics, and rotor installation constraints into the design optimization.

\appendix[Derivations for the Geometric Freedom]
\subsection{Polynomial of the Thrust Directions}
\label{app:polynomial}

Let \(\omega_i=e^{\mathrm j\varphi_i}\) denote the six roots. The thrust directions satisfy
\[
    \omega_1+\cdots+\omega_6=0,\qquad
    \omega_1^2+\cdots+\omega_6^2=0.
\]
Expanding the product gives
\[
\begin{aligned}
    \prod_{i=1}^{6}(x-\omega_i)
    ={}&x^6-\Omega_1x^5+\Omega_2x^4-\Omega_3x^3\\
    &+\Omega_4x^2-\Omega_5x+\Omega_6,
\end{aligned}
\]
where \(\Omega_k\) is the sum of all products of \(k\) roots with distinct indices. The first equation gives \(\Omega_1=0\). Squaring it gives
\[
    0=(\omega_1+\cdots+\omega_6)^2
    =(\omega_1^2+\cdots+\omega_6^2)+2\Omega_2,
\]
so \(\Omega_2=0\) by the second equation. Since each root lies on the unit circle, \(1/\omega_i=\omega_i^*\). A product of five roots equals \(\Omega_6\) divided by the missing root, so \(\Omega_5=\Omega_6\,\Omega_1^*=0\). Similarly, a product of four roots equals \(\Omega_6\) divided by the two missing roots, so \(\Omega_4=\Omega_6\,\Omega_2^*=0\). Hence,
\[
    \prod_{i=1}^{6}(x-\omega_i)=x^6-\Omega_3x^3+\Omega_6,
\]
which is~\eqref{eq:arrangement_polynomial} with \(k_3=-\Omega_3\) and \(k_0=\Omega_6\).

\subsection{Free Geometric Parameters}
\label{app:free_parameters}

This subsection derives the equation counts in Table~\ref{tab:geometric_freedom} from the \(5N_p\) geometric parameters introduced in Section~\ref{subsec:geometric_freedom}.

\noindent\textit{Coupling (Condition~\ref{cond:orthogonality}).} This condition appears in the first three rows of the table. By~\eqref{eq:allocation_blocks}, it becomes
\[
    \sum_{i=1}^{N_p}(p_i\times u_i)u_i^\top +\sum_{i=1}^{N_p}\kappa_i s_i u_iu_i^\top =0.
\]
This is a \(3\times3\) matrix equation, so it contains nine scalar equations. Consider the sum of the three diagonal ones. The first term vanishes because \((p_i\times u_i)^\top u_i=0\), and \(u_i^\top u_i=1\) in the second, which leaves
\begin{equation}
    \sum_{i=1}^{N_p}\kappa_i s_i=0.
    \label{eq:spin_balance}
\end{equation}
This equation contains only the spins and not the geometry. Once the spins satisfy it, \(8\) equations remain, so Condition~\ref{cond:orthogonality} removes \(8\) parameters.

\noindent\textit{Force authority.} This bound is derived only for \(N_p=6\). Condition~\ref{cond:inclination} fixes the inclination of each \(u_i\), removing \(6\) angles and leaving \(\varphi_1,\ldots,\varphi_6\). Condition~\ref{cond:authority_force} gives the four equations in~\eqref{eq:authority_arrangement}, removing \(4\) more. Together with the \(8\) coupling equations from Condition~\ref{cond:orthogonality}, \(18\) parameters are constrained and \(12\) remain free.

\noindent\textit{Minimum singular value.} Condition~\ref{cond:force_isotropy} is a symmetric \(3\times3\) matrix equation, containing six distinct scalar equations. The sum of its three diagonal entries is \(\sum_{i=1}^{N_p}u_i^\top u_i=N_p\), which holds automatically for unit vectors, so it removes \(5\) parameters. Condition~\ref{cond:minimum_moment} is an inequality and removes none. With the \(8\) coupling equations from Condition~\ref{cond:orthogonality}, \(5N_p-13\) parameters remain free (\(17\) for \(N_p=6\)).

\noindent\textit{Condition number.} Condition~\ref{cond:force_isotropy} removes \(5\) parameters and Condition~\ref{cond:orthogonality} removes \(8\). Condition~\ref{cond:moment_isotropy} is also a symmetric \(3\times3\) matrix equation, but the \(a_{\tau,i}\) are not unit vectors, so none of its six equations holds automatically. It removes \(6\) parameters, leaving \(5N_p-19\) free (\(11\) for \(N_p=6\)).

\noindent\textit{Hover effort.} Condition~\ref{cond:alignment} fixes both angles of every \(u_i\) and removes \(2N_p\) parameters (\(12\) for \(N_p=6\)). Moment balance in hover requires
\[
    \left(\sum_{i=1}^{N_p}p_i\right)\times f_h+\left(\sum_{i=1}^{N_p}\kappa_i s_i\right)f_h=0.
\]
The first term is perpendicular to \(f_h\) and the second is along \(f_h\), so both must vanish. The second yields the same spin equation as above, while the first constrains the two horizontal components of \(\sum_{i=1}^{N_p}p_i\) to zero, placing the rotor centroid on the line through the centre of mass along \(f_h\). This removes \(2\) parameters, leaving \(3N_p-2\) free (\(16\) for \(N_p=6\)).

These counts assume that the equations are independent. For special geometries, such as two coinciding triads, some equations repeat and more parameters remain free.

\section*{Data availability}
The MATLAB source code, configuration files, saved optimization results, tables, and figures for the four numerical studies are available at \url{https://github.com/ANCL/FA_multirotor_toolkit}.

\section*{Acknowledgment}
The authors thank Prof. Antonio Franchi (University of
Twente, The Netherlands, and Sapienza University of Rome,
Italy) for his valuable and constructive
feedback on this work.

\section*{Declaration of generative AI and AI-assisted technologies in the manuscript preparation process}
During the preparation of this work, the authors used ChatGPT (OpenAI) to rephrase and simplify parts of the text, and to review and debug the toolkit and analysis code. After using this tool, the authors reviewed and edited the content as needed and take full responsibility for the content of the published article.

\bibliographystyle{IEEEtran}
\bibliography{ref}

\end{document}